\pdfoutput=1
\documentclass[10pt,twocolumn,letterpaper]{article}
\usepackage[T1]{fontenc}
\usepackage[pagenumbers]{cvpr}%
\usepackage{cuted}%
\usepackage{amsmath}
\usepackage{colortbl}
\definecolor{dropcol}{rgb}{0.84,0.19,0.15}
\definecolor{gaincol}{rgb}{0.10,0.60,0.30}
\definecolor{cvprblue}{rgb}{0.21,0.49,0.74}
\usepackage[pagebackref,breaklinks,colorlinks,allcolors=cvprblue]{hyperref}

\newcommand{\benchname}{OPTIC}

\newcommand{\Sm}{S_{\mathrm{Match}}}
\newcommand{\Sob}{S_{\mathrm{Object}}}
\newcommand{\Ssp}{S_{\mathrm{Spatial}}}

\usepackage{microtype}
\AtBeginDocument{\setlength{\parfillskip}{0pt plus 0.75\columnwidth}}
\newcommand{\refc}[1]{\textcolor{black!45}{#1}}
\newlength{\sdwidth}
\AtBeginDocument{\settowidth{\sdwidth}{\tiny$\pm$00.0}}  %
\newcommand{\sd}[1]{\hspace{1pt}\makebox[\sdwidth][l]{\tiny\color{black!45}$\pm$#1}}  %
\newcommand{\sdz}{\hspace{1pt}\makebox[\sdwidth]{}}  %
\makeatletter
\renewcommand\paragraph{\@startsection{paragraph}{4}{\z@}{1.5ex \@plus .5ex \@minus .2ex}{-1em}{\normalfont\normalsize\bfseries}}
\makeatother
\makeatletter\@secpenalty=0\makeatother %

\usepackage{titletoc}
\usepackage{placeins}\usepackage{float}%
\DeclareUnicodeCharacter{2019}{'}%
\title{What to Follow in In-Context Imitation Learning}
\author{%
Xianjie Dai$^{1,*}$ \quad Li Mi$^{2,*}$ \quad Ahmad Mouri Zadeh Khaki$^{1}$ \quad Kyunghwan Choi$^{1}$\\
Mohamed Elhoseiny$^{3}$ \quad Heye Huang$^{1,\dagger}$ \quad Jian Ding$^{3,\dagger}$\\[0.5em]
$^{1}$KAIST \quad $^{2}$ETH Zurich \quad $^{3}$KAUST\\[0.3em]
{\tt\small \{xianjiedai, ahmadmouri, kh.choi, heye.huang\}@kaist.ac.kr}\\
{\tt\small li.mi@ethz.ch \quad mohamed.elhoseiny@kaust.edu.sa \quad jianding101@gmail.com}\\[0.3em]
{\normalsize $^{*}$Equal contribution \quad $^{\dagger}$Corresponding authors}%
}

\begin{document}

\maketitle

\begin{abstract}
In-context imitation learning (ICIL) allows a robot policy to perform tasks in a new scene following demonstrations. A demonstration, however, shows many cues that the task may depend on, such as the object the robot handles and the position the robot operates in. When these cues diverge in the test scene, a policy must decide what to follow: for example, whether to act on the demonstrated object or at the demonstrated position.
In common simulation benchmarks, object and position cues are mostly aligned between demonstrations and test scenes, so a success does not show which one the policy followed. To tell the two cues apart, we introduce \benchname{}, a benchmark with two tests: in Object-follow, only the object matches the demonstration; in Spatial-follow, only the position does.
With \benchname{}, we evaluate six ICIL manipulation policies, both end-to-end and optimization-based, on placement, pouring, and insertion tasks, each at three generalization levels.
Experimental results show that, when trained on pairs that share both cues, the policies we test tend to follow the position: in the Spatial-follow test they keep 93.7\% of their success when both cues match, but in the Object-follow test only 1.7\%.
This preference comes from the training pairs: when they share only the object, the policies stop following the position, and Object-follow success rises to 34.2\%. One model can follow either cue when a signal tells it what to follow. Analysis on \benchname{} diagnoses diverse behaviors of different ICIL policies with controlled experimental settings, providing evidence and insights for building the next generation of ICIL policies and benchmarks.

\end{abstract}

\begin{figure}[t]
\centering

\includegraphics[width=\linewidth]{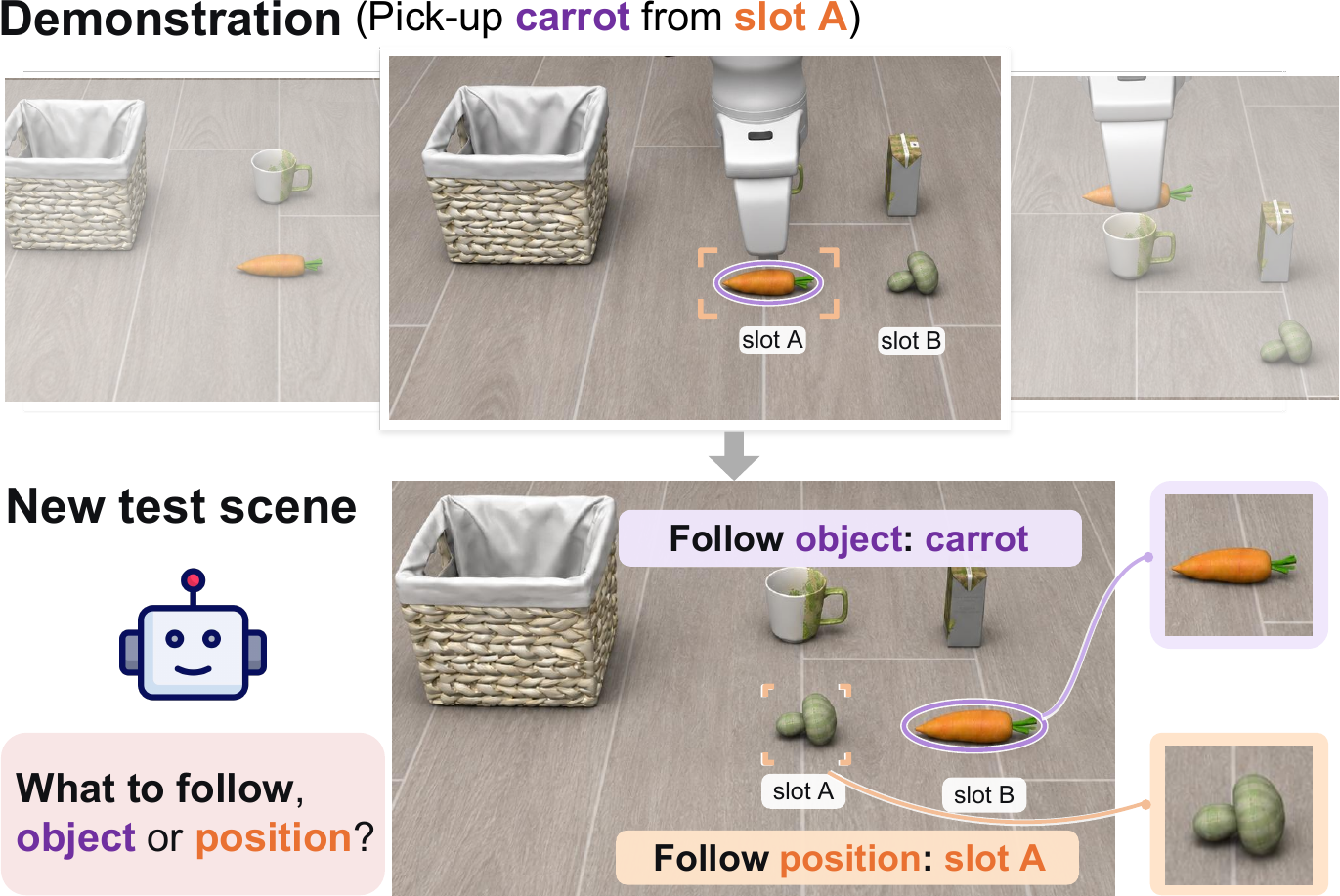}%

\caption{\textbf{What to follow? \benchname{} evaluates whether ICIL policies follow object or position cues in the demonstrations.}
The demonstration shows the robot picking up the carrot from slot~A, which gives two cues: the object (the carrot) and its position (slot~A). In a new scene, a trained ICIL policy needs to decide what to follow. Following the object selects the carrot; following the demonstrated position selects the mushroom at slot A.}
\label{fig:teaser}
\end{figure}

\section{Introduction}
\label{sec:introduction}

An in-context imitation learning (ICIL) policy takes a demonstration, a recorded episode of a task, as input and performs that task in a new scene, without updating its weights~\cite{duan2017one,finn2017one,fu2024icrt,vosylius2025instant}. A demonstration, however, shows many cues that the task may depend on, such as the object the robot handles, the position the robot operates in, and the motion path. As shown in Fig.~\ref{fig:teaser}, if a demonstration takes a carrot from slot~A, and in the new scene the carrot lies in slot~B and a mushroom in slot~A, the policy may take either one: the carrot if it \textit{follows the object}, or the mushroom if it \textit{follows the position}. Both abilities matter in practice: fetching a moved object needs \emph{following the object}, and wiping where an object stood needs \emph{following the position}.  In this work, we ask which cue an ICIL policy follows in a demonstration, and what shapes this choice.

Current training and evaluation leave this question open. Most ICIL methods train on pairs of episodes of the same task.
One is used as the demonstration and the other as the target episode to imitate~\cite{fu2024icrt,nguyen2026iclr,patel2026behavior,ding2026contextflow,wang2026instantfold,zhou2026zerowam}.
Common simulation benchmarks such as LIBERO~\cite{liu2023libero} change an object's appearance or the table layout but vary its position little. 
When the object keeps its position, following the object and following the position give the same action.
Training and evaluation then do not require the policy to choose between the two cues, and a success in evaluation does not show which one it followed.
Studies of in-context learning in language models have addressed a similar problem by constructing examples in which the two candidate cues predict different answers~\cite{min2022rethinking,si2023measuring}. To our knowledge, ICIL has not yet been evaluated with a comparable test. 

\begin{figure*}[t]
 \centering
 \includegraphics[width=\textwidth]{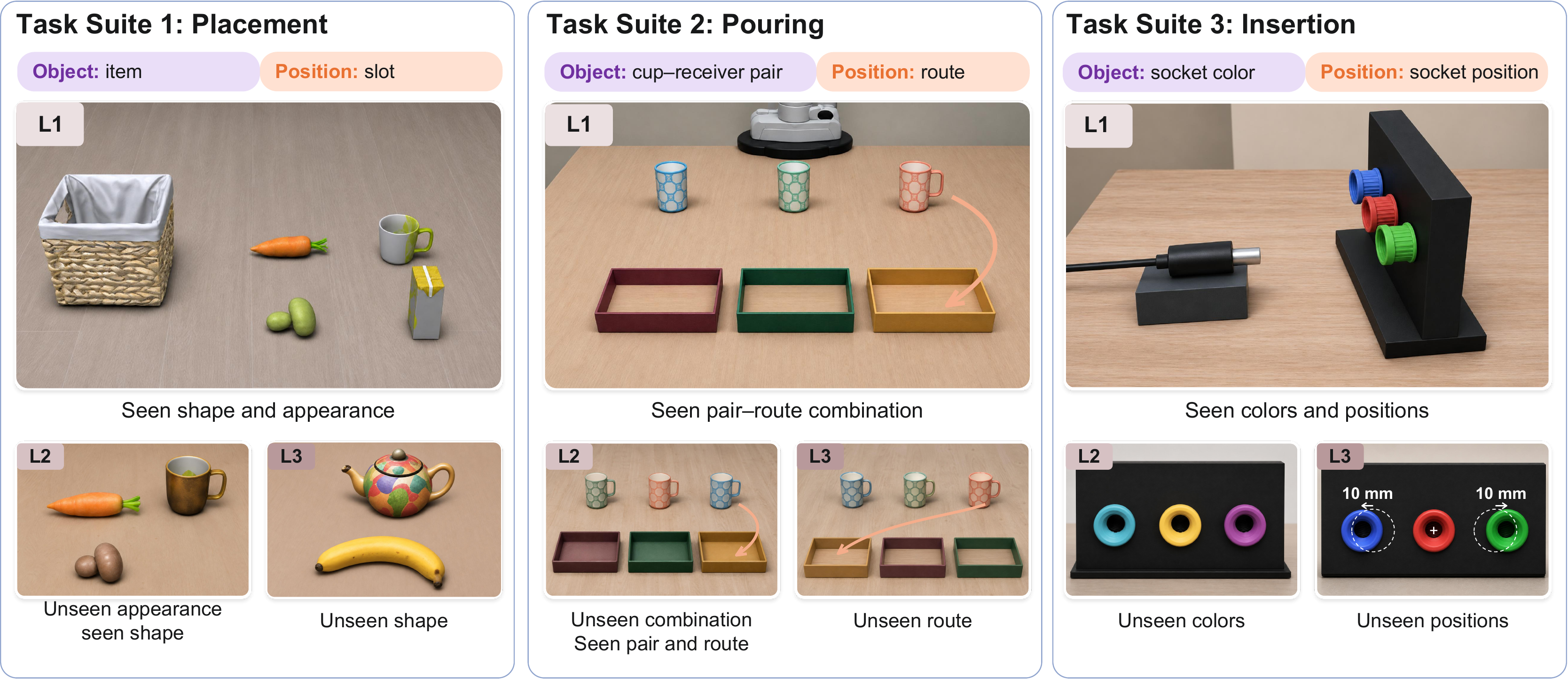}
 \caption{\textbf{\benchname{} consists of three task suites, each at three generalization levels.}
Each suite defines its own object and position.
L1 uses seen task conditions.
At L2, Placement introduces unseen appearances while preserving
shape, Pouring introduces unseen combinations of seen
cup--receiver pairs and seen routes, and Insertion introduces
unseen socket colors.
At L3, Placement introduces unseen shapes, Pouring introduces
unseen routes between seen start and end positions, and
Insertion moves the outer sockets by 10\,mm.
The Object-follow test, Spatial-follow test, and Match test
are evaluated at every level.}
 \label{fig:overview}
\end{figure*}

We therefore build Object-or-Position Tests for In-Context imitation learning (\textbf{\benchname{}}), a benchmark that makes this question testable. It focuses on two of the most common cues, the \textit{object} and its \textit{position}, and fixes every other cue to make the analysis controllable. 
As in common simulation benchmarks, a demonstration may share both the object and its position with the new scene; we use this case as the reference and call it the \emph{Match test}. \benchname{} adds two tests, the \emph{Object-follow test} and the \emph{Spatial-follow test}, with demonstrations that share only the object or only the position, so that only following the object or only following the position succeeds. Three task suites define the object and the position differently, each tested at three levels, from the training conditions to an unseen appearance, shape, route, or position (Fig.~\ref{fig:overview}). 

With \benchname{}, we then study what shapes this choice. We train six existing ICIL policies on the same recorded episodes under different pairings, evaluate each in the three tests, and address three questions in turn: (1) which cue a policy follows by default; (2) whether the pairing can change it; and (3) whether one model can hold both abilities. Our main contributions are as follows:

\begin{itemize}
    \item We introduce \benchname{}, a diagnostic benchmark that separates object and position cues in demonstrations to reveal what ICIL policies follow, covering placement, pouring, and insertion, each at three generalization levels.
    \item Using \benchname{}, we find that six ICIL policies follow the position when trained on pairs that share both cues, that re-pairing the same recorded episodes changes this behavior, and that one model can hold both abilities when a signal tells it what to follow.
    \item We analyze failures and rollouts and find that end-to-end policies tend to reuse behaviors seen in training, whereas the optimization-based policy we test takes its target from the demonstration. This contrast exposes limitations of current ICIL policies and suggests directions for future ones.
\end{itemize}

\section{Related Work}
\label{sec:related_work}

\paragraph{In-context imitation learning.}
Which cues of a demonstration an imitator should follow is a long-standing question in learning from demonstration~\cite{argall2009survey}, and imitation learners can adopt whatever correlate predicts the expert in their training data~\cite{dehaan2019causal}. One-shot and meta-imitation methods first conditioned a policy on a demonstration of a task from a fixed family~\cite{duan2017one,finn2017one,james2018task,dasari2020transformers}. Most current ICIL methods are end-to-end: they generate actions directly from a demonstration given as a sequence of observations and actions (ICRT~\cite{fu2024icrt}, RoboSSM~\cite{yoo2025robossm}, ICLR~\cite{nguyen2026iclr}, BPP~\cite{patel2026behavior}, RICL~\cite{sridhar2025ricl}, ContextFlow~\cite{ding2026contextflow}, Instant Policy~\cite{vosylius2025instant}, Instant-Fold~\cite{wang2026instantfold}). Optimization-based methods instead predict correspondences between the demonstration and the scene and derive the actions through geometric optimization (IMOP~\cite{zhang2024imop}). Both kinds most often train on two episodes of the same task. 
Recent systems scale ICIL through large-scale pretraining, synthetic data, and test-time training~\cite{skild2026s1,zhou2026zerowam,qian2026synthicl,jiang2026robottt,feng2026wamttt}, and large language and vision--language models can act from demonstrations without further training~\cite{dipalo2024keypoint,yin2025incontext,cheng2026gptpolicy}. Some methods choose by design what to keep from a demonstration, such as its intent (MINT~\cite{huang2026mint}) or a structured description of the task (StellaVLA~\cite{xu2026stellavla}). However, ICIL methods are evaluated by success on new tasks and scenes; to our knowledge, what a policy follows from the demonstration has not been measured. With \benchname{}, we fill the gap by providing diagnostic analysis of six ICIL policies, both end-to-end and optimization-based.

\paragraph{In-context learning analyses in language models.}

In language models, analyses of in-context learning ask what a model takes from its examples: whether it recognizes a task learned in pretraining or learns a new one~\cite{xie2022explanation,pan2023what}. Empirical studies test this with designed examples, such as random or flipped labels~\cite{min2022rethinking,wei2023larger} or examples consistent with two features~\cite{si2023measuring}. Like these studies, we build test examples on which two features predict different answers; here, the two features are the object and the position of a demonstration. Our setting differs from theirs in two ways. First, a demonstration must be matched to a new scene before its object can be followed. Second, we vary the training data, as some studies of in-context learning do~\cite{chan2022data,raventos2023pretraining}: we retrain each policy on the same recorded episodes paired in different ways to see how the pairing changes what it follows.

\paragraph{Evaluating imitation policies.}
Benchmarks for imitation and ICIL, such as LIBERO~\cite{liu2023libero}, VIMA~\cite{jiang2023vima}, Colosseum~\cite{pumacay2024colosseum}, LMAct~\cite{ruoss2025lmact} and V-ICAL~\cite{fan2026vical}, change the appearance or layout of the test scene, but objects mostly keep their positions, so a success does not show which cue the policy followed. Analysis of manipulation benchmarks finds that many test situations can be solved by memorizing the training situations rather than by using the conditioning~\cite{zhou2025liberopro,jiang2026benchmarking,fei2025libero}. 
Recent diagnostics for vision--language--action models set the instruction against the scene~\cite{fang2026vision} or against visual cues~\cite{qian2026libero}, but they test language instructions, not demonstrations. 
The Imitator Game~\cite{zhou2026imitator} grades imitation as the test scene moves further from the demonstration, yet at every level what to do remains unambiguous. \benchname{} instead sets the object and position cues against each other, and varies the training pairing.

\section{\texorpdfstring{The \benchname{} Benchmark}{The OPTIC Benchmark}}
\label{sec:benchmark}
In this section, we provide detailed descriptions of \benchname{}, including the problem definition, tasks, generalization levels, training pairings, evaluation settings, and evaluated policies.

\subsection{Problem Definition}
An ICIL policy $\pi(a \mid c, s)$ outputs an action $a$ from the current state $s$ and a context $c$. The context holds a demonstration $d$, a recorded episode of the task. 
The policy performs the task in a   \emph{target scene}. 
In training, the target scene comes from a recorded episode $t$, the \emph{target episode}, and the policy learns to reproduce its actions; at test time, only the target scene is given, and the policy produces the actions. 
Each episode handles one object $o$ at one position $p$, which we regard as \emph{cues} (Sec.~\ref{sec:introduction}), written $(o_d, p_d)$ for the demonstration and $(o_t, p_t)$ for the target. 
Everything else, such as the motion path, the grasp, and the layout of the other objects, is fixed by construction.

\subsection{Tasks and Generalization Levels}
\label{sec:suites}

Three task suites built on LIBERO~\cite{liu2023libero} realize the two cues. Each is tested at three levels, defined by what differs from training. L1 keeps the training conditions; L2 and L3 differ per suite (Fig.~\ref{fig:overview}): 
\begin{itemize}[leftmargin=1em,labelsep=0.4em,itemsep=1pt,parsep=0pt,topsep=2pt,partopsep=0pt]
\item \textbf{Placement (Suite~1):} the robot takes one of four items from its slot and places it in a basket. The object is the item and the position is its slot, and L2 and L3 test items of unseen appearance and unseen shape, respectively.
\item \textbf{Pouring (Suite~2):} the robot lifts a cup and pours its candies into a receiver. The object is the cup--receiver pair and the position is the route from start to end; L2 tests an unseen combination of a trained pair and a trained route, and L3 an unseen route whose start and end appear in training.
\item \textbf{Insertion (Suite~3):} the robot inserts a plug into one of the three color-coded sockets. The object is the socket color and the position is where the socket is; L2 tests unseen colors, and L3 the outer sockets moved by 10\,mm.
\end{itemize}
All three tests are run at every level, with 
60 rollouts per model and test, and the main text pools the three levels of a suite (180 rollouts per cell). Details of the suite construction are in Sec.~\ref{sec:supp_bench}.

\begin{figure*}[t]
\centering
\includegraphics[width=\textwidth]{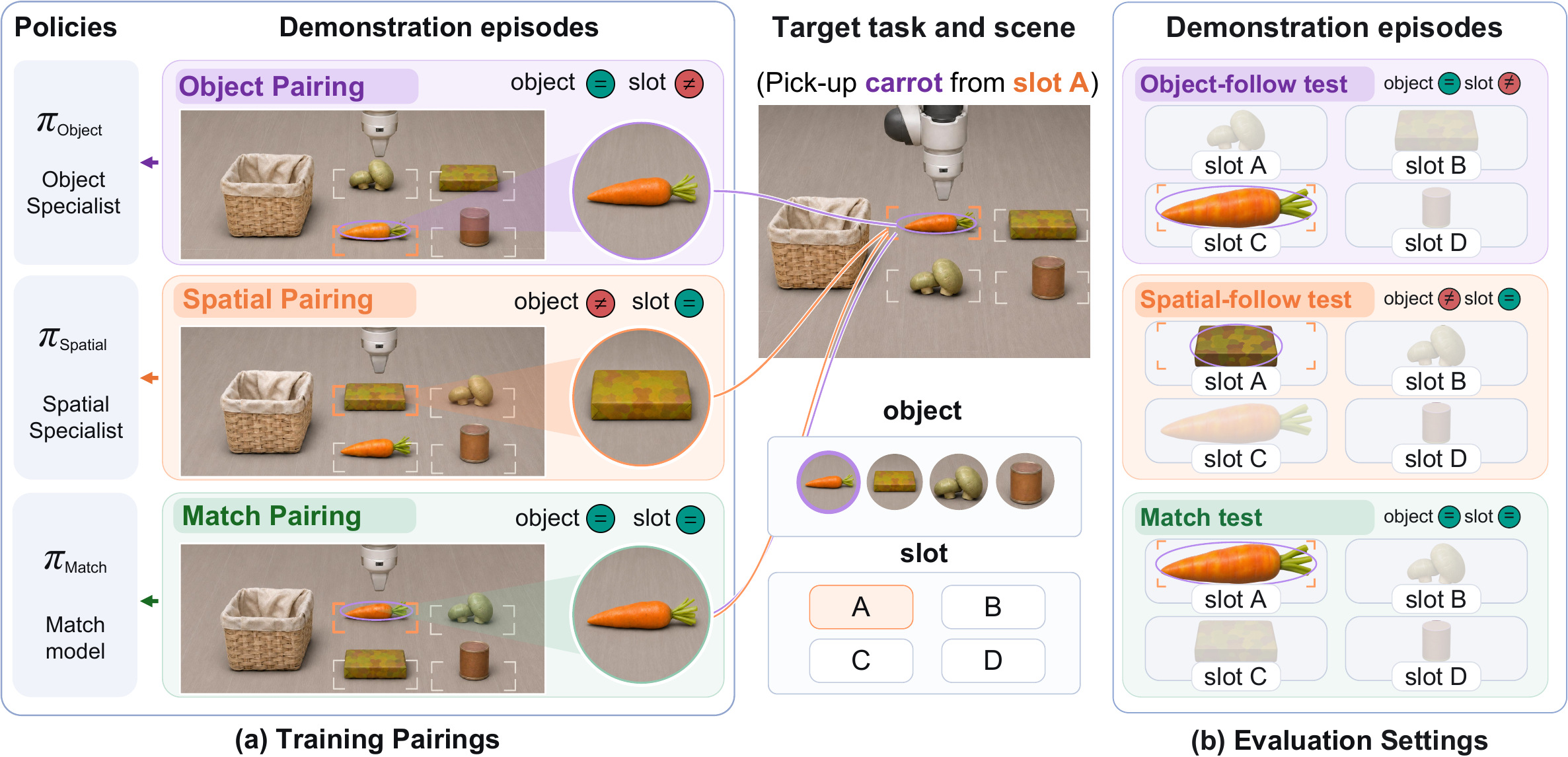}
\caption{\textbf{Training pairings and evaluation settings in the \benchname{} Benchmark.}
(a) Training: each target episode is paired with a demonstration showing the same object at a different position (Object pairing), a different object at the same position (Spatial pairing), or the same object at the same position (Match pairing).
For each architecture, a separate model is trained on each pairing.
All pairings draw on the same recorded episodes.
(b) Testing: every model is tested with all three kinds of demonstration.
The target scene and its correct action stay fixed, while the demonstration changes to share only the object (Object-follow test), only the position (Spatial-follow test), or both (Match test).}
\label{fig:pairing}
\end{figure*}

\subsection{Training Pairings}
We train each policy under three pairings (Fig.~\ref{fig:pairing}a). The pairings differ only in which demonstration each target episode is paired with; the architecture, the training recipe, and the recorded episodes stay the same. Throughout the paper, \emph{Spatial} in a name refers to the position cue.
\label{sec:training_pair}
\begin{itemize}[leftmargin=1em,labelsep=0.4em,itemsep=1pt,parsep=0pt,topsep=2pt,partopsep=0pt]
\item \textbf{Spatial pairing}: each target episode is paired with an episode of another object at the same position ($o_d \neq o_t$, $p_d = p_t$). Only following the position reproduces the target. We call the resulting models the \textbf{Spatial specialists} ($\pi_{\mathrm{Spatial}}$).
\item \textbf{Object pairing}: each target episode is paired with an episode of the same object at another position ($o_d = o_t$, $p_d \neq p_t$). Only following the object reproduces the target. We call the resulting models the \textbf{Object specialists} ($\pi_{\mathrm{Object}}$).
\item \textbf{Match pairing}: each target episode is paired with another episode of the same task, which in our suites shows the same object at the same position ($o_d = o_t$, $p_d = p_t$). Following either cue reproduces the target. We call the resulting models the \textbf{Match models} ($\pi_{\mathrm{Match}}$).
\end{itemize}

\begin{table*}[t]
\centering
\caption{\textbf{What the Match models follow.} Success (\%) of models trained with the Match pairing and evaluated under three demonstration types (Match, Spatial-follow, and Object-follow), averaged across all generalization levels. We focus on $\Ssp$ and $\Sob$, with $\Sm$ reported as a reference. Bold: the higher of $\Ssp$ and $\Sob$. $^{\dagger}$GPT-Policy is evaluated zero-shot in our task suites.}
\label{tab:match}
\footnotesize\setlength{\tabcolsep}{3.2pt}\renewcommand{\arraystretch}{1.12}

\begin{tabular}{@{}cl*{3}{r}@{}p{5pt}@{}*{3}{r}@{}p{5pt}@{}*{3}{r}@{}}
\toprule

 & & \multicolumn{3}{c}{Suite 1 Placement} & & \multicolumn{3}{c}{Suite 2 Pouring} & & \multicolumn{3}{c}{Suite 3 Insertion} \\
\cmidrule(lr){3-5}\cmidrule(lr){7-9}\cmidrule(lr){11-13}
Pairing & Policy & \refc{$\Sm$} & $\Ssp$ & $\Sob$ &  & \refc{$\Sm$} & $\Ssp$ & $\Sob$ &  & \refc{$\Sm$} & $\Ssp$ & $\Sob$  \\
\midrule
\textsc{--} & GPT-Policy$^{\dagger}$ & \refc{99.4} & 0.0 & \textbf{99.4} &  & \refc{100.0} & 0.0 & \textbf{83.3} &  & \refc{98.3} & 0.0 & \textbf{97.2}  \\
\midrule
\textsc{Match} & ICRT & \refc{77.2} & \textbf{57.8} & 0.0 &  & \refc{66.7} & \textbf{66.7} & 0.0 &  & \refc{77.8} & \textbf{77.8} & 0.0  \\
 & ICLR & \refc{76.7} & \textbf{57.8} & 0.0 &  & \refc{66.7} & \textbf{66.7} & 0.0 &  & \refc{80.0} & \textbf{82.2} & 0.0  \\
 & BPP & \refc{66.1} & \textbf{63.9} & 0.0 &  & \refc{68.9} & \textbf{71.7} & 0.0 &  & \refc{95.0} & \textbf{95.0} & 0.0  \\
 & ContextFlow & \refc{62.2} & \textbf{60.6} & 0.0 &  & \refc{68.9} & \textbf{68.3} & 0.0 &  & \refc{68.3} & \textbf{72.2} & 0.0  \\
 & Instant-Fold & \refc{63.3} & \textbf{54.4} & 0.0 &  & \refc{66.7} & \textbf{65.6} & 0.0 &  & \refc{55.6} & \textbf{57.8} & 0.0  \\
 & IMOP & \refc{76.7} & \textbf{32.2} & 23.3 &  & \refc{52.2} & \textbf{54.4} & 0.0 &  & \refc{71.1} & \textbf{68.3} & 0.0  \\
\bottomrule
\end{tabular}
\end{table*}

\subsection{Evaluation Settings}
\label{sec:tests}
We measure the two abilities, following the object and following the position, each with its own test (Fig.~\ref{fig:pairing}b). 
The policy is supposed to output the correct action $a^\star$ in a target scene with object $o_t$ at position $p_t$, for example, taking the carrot from slot~A. A single demonstration with object $o_d$ at position $p_d$ is given. The target scene and $a^\star$ stay fixed, and the three tests differ in what the demonstration shares with the target:
\begin{itemize}[leftmargin=1em,labelsep=0.4em,itemsep=1pt,parsep=0pt,topsep=2pt,partopsep=0pt]
\item \textbf{Object-follow test} ($\Sob$): $o_d = o_t$, $p_d \neq p_t$. Only following the object reaches $a^\star$.
\item \textbf{Spatial-follow test} ($\Ssp$): $o_d \neq o_t$, $p_d = p_t$. Only following the position reaches $a^\star$.
\item \textbf{Match test} ($\Sm$): $o_d = o_t$, $p_d = p_t$. Following either cue reaches $a^\star$.
\end{itemize}
The target scene does not mark which object to act on, so only the demonstration can tell the policy what $a^\star$ is.
We report $\Sob$, $\Ssp$ and $\Sm$, the success rates under the three kinds of demonstration, and compare each test with the Match test: a policy follows the object if it succeeds whenever the object is shared, so that $\Sob \approx \Sm$, and it follows the position if it succeeds whenever the position is shared, so that $\Ssp \approx \Sm$. We summarize each policy by the share of its Match-test success that it keeps in each test, $\Ssp/\Sm$ and $\Sob/\Sm$. A policy that ignores the demonstration acts the same in all three tests, so both ratios are near 1.

\subsection{Evaluated Policies}
\label{sec:models}
We evaluate six trained policies and one zero-shot agent (details in Sec.~\ref{sec:supp_policies}):
\begin{itemize}[leftmargin=1em,labelsep=0.4em,itemsep=1pt,parsep=0pt,topsep=2pt,partopsep=0pt]
\item \textbf{End-to-end policies} directly generate actions conditioned on a demonstration provided as a sequence of observations and actions. Examples include ICRT~\cite{fu2024icrt}, ICLR~\cite{nguyen2026iclr}, BPP~\cite{patel2026behavior}, ContextFlow~\cite{ding2026contextflow}, and Instant-Fold~\cite{wang2026instantfold}.

\item \textbf{Optimization-based policies} predict correspondences between the demonstration and the target scene, then derive actions through geometric optimization, as in IMOP~\cite{zhang2024imop}.

\item \textbf{VLM agent-based policies} leverage large vision--language models to generate actions without task-specific training, as in GPT-Policy~\cite{cheng2026gptpolicy}.

\end{itemize}
Note that ContextFlow and GPT-Policy also take a sentence with the demonstration. ContextFlow by default receives a task description; unless stated otherwise, we give both a fixed sentence instead, which only asks the policy to do the same as the demonstration (Sec.~\ref{sec:switch} tests task descriptions). 

\section{Experiments and Analyses}
\label{sec:results}

\begin{table*}[t]
\centering
\caption{\textbf{What the re-paired specialists follow.} Success (\%) averaged across levels, reported as mean and std over three training runs ($n=180$ each). Each specialist is evaluated with all three demonstration types. Bold marks the test that shares the same cue as the training pairing. Gray indicates the Match test. Average denotes the mean across the three suites. ContextFlow uses a fixed sentence. Values 66.7\% with zero std arise when a policy succeeds at two levels and fails at the third. Per-level results are in Sec.~\ref{sec:supp_perlevel}.}
\label{tab:follow}
\footnotesize\setlength{\tabcolsep}{3.4pt}\renewcommand{\arraystretch}{1.12}

\begin{tabular}{@{}ll*{3}{r}@{}p{5pt}@{}*{3}{r}@{}p{5pt}@{}*{3}{r}@{}p{5pt}@{}*{3}{r}@{}}
\toprule
 & & \multicolumn{3}{c}{Suite 1 Placement} & & \multicolumn{3}{c}{Suite 2 Pouring} & & \multicolumn{3}{c}{Suite 3 Insertion} & & \multicolumn{3}{c}{Average} \\
\cmidrule(lr){3-5}\cmidrule(lr){7-9}\cmidrule(lr){11-13}\cmidrule(lr){15-17}
Pairing & Policy & \refc{$\Sm$} & $\Ssp$ & $\Sob$ & & \refc{$\Sm$} & $\Ssp$ & $\Sob$ & & \refc{$\Sm$} & $\Ssp$ & $\Sob$ & & {\refc{$\Sm$}} & {$\Ssp$} & {$\Sob$} \\
\midrule
\textsc{Spatial} & ICRT & \refc{53.3}\sd{5.0} & \textbf{53.1}\sd{1.8} & 0.0\sdz & & \refc{66.7}\sd{0.0} & \textbf{66.7}\sd{0.0} & 0.0\sdz & & \refc{81.1}\sd{6.7} & \textbf{80.7}\sd{7.1} & 0.0\sdz & & \refc{67.0} & \textbf{66.9} & 0.0 \\
 & ICLR & \refc{47.0}\sd{4.2} & \textbf{46.1}\sd{6.2} & 0.0\sdz & & \refc{66.9}\sd{0.6} & \textbf{66.7}\sd{0.0} & 0.0\sdz & & \refc{77.4}\sd{0.6} & \textbf{77.8}\sd{0.0} & 0.0\sdz & & \refc{63.8} & \textbf{63.5} & 0.0 \\
 & BPP & \refc{72.4}\sd{2.3} & \textbf{68.5}\sd{4.0} & 0.0\sdz & & \refc{66.7}\sd{2.4} & \textbf{67.2}\sd{1.5} & 0.0\sdz & & \refc{96.3}\sd{1.3} & \textbf{96.3}\sd{1.3} & 0.0\sdz & & \refc{78.5} & \textbf{77.3} & 0.0 \\
 & ContextFlow & \refc{65.7}\sd{8.0} & \textbf{65.2}\sd{3.7} & 0.0\sdz & & \refc{63.7}\sd{3.9} & \textbf{63.3}\sd{2.0} & 0.0\sdz & & \refc{83.0}\sd{7.0} & \textbf{81.3}\sd{9.9} & 0.0\sdz & & \refc{70.8} & \textbf{69.9} & 0.0 \\
 & Instant-Fold & \refc{53.7}\sd{2.3} & \textbf{53.0}\sd{5.7} & 0.0\sdz & & \refc{69.8}\sd{6.4} & \textbf{70.2}\sd{7.1} & 0.0\sdz & & \refc{69.1}\sd{4.7} & \textbf{69.3}\sd{5.0} & 0.0\sdz & & \refc{64.2} & \textbf{64.1} & 0.0 \\
 & IMOP & \refc{77.2}\sd{0.0} & \textbf{61.1}\sd{1.5} & 0.2\sd{0.3} & & \refc{52.0}\sd{1.2} & \textbf{54.6}\sd{1.2} & 0.0\sdz & & \refc{70.2}\sd{6.9} & \textbf{71.5}\sd{9.0} & 0.0\sdz & & \refc{66.5} & \textbf{62.4} & 0.1 \\
\midrule
\textsc{Object} & ICRT & \refc{0.0}\sdz & 0.0\sdz & \textbf{16.9}\sd{5.7} & & \refc{3.7}\sd{5.9} & 3.7\sd{5.9} & \textbf{13.7}\sd{2.3} & & \refc{4.3}\sd{6.9} & 4.6\sd{7.5} & \textbf{33.5}\sd{5.7} & & \refc{2.7} & 2.8 & \textbf{21.4} \\
 & ICLR & \refc{0.0}\sdz & 0.0\sdz & \textbf{4.3}\sd{7.4} & & \refc{5.9}\sd{4.2} & 6.3\sd{4.2} & \textbf{12.2}\sd{1.1} & & \refc{10.2}\sd{17.6} & 9.8\sd{16.5} & \textbf{40.0}\sd{6.9} & & \refc{5.4} & 5.4 & \textbf{18.8} \\
 & BPP & \refc{17.2}\sd{2.0} & 15.7\sd{2.2} & \textbf{17.2}\sd{2.5} & & \refc{1.1}\sd{0.6} & 0.9\sd{0.3} & \textbf{16.5}\sd{0.6} & & \refc{0.0}\sdz & 0.0\sdz & \textbf{50.4}\sd{1.2} & & \refc{6.1} & 5.6 & \textbf{28.0} \\
 & ContextFlow & \refc{6.5}\sd{0.3} & 5.6\sd{1.0} & \textbf{9.1}\sd{0.8} & & \refc{6.1}\sd{3.9} & 6.3\sd{4.6} & \textbf{14.3}\sd{2.6} & & \refc{0.6}\sd{0.6} & 0.2\sd{0.3} & \textbf{33.5}\sd{12.3} & & \refc{4.4} & 4.0 & \textbf{19.0} \\
 & Instant-Fold & \refc{6.3}\sd{1.4} & 5.0\sd{0.6} & \textbf{10.2}\sd{1.3} & & \refc{8.9}\sd{1.0} & 7.6\sd{2.3} & \textbf{9.3}\sd{1.4} & & \refc{2.6}\sd{2.2} & 2.6\sd{0.3} & \textbf{12.6}\sd{0.3} & & \refc{5.9} & 5.1 & \textbf{10.7} \\
 & IMOP & \refc{76.1}\sd{3.1} & 0.0\sdz & \textbf{78.3}\sd{2.4} & & \refc{52.8}\sd{0.6} & 0.0\sdz & \textbf{55.7}\sd{0.8} & & \refc{39.4}\sd{26.1} & 1.3\sd{0.3} & \textbf{4.8}\sd{5.9} & & \refc{56.1} & 0.4 & \textbf{46.3} \\
\bottomrule
\end{tabular}
\end{table*}

Secs.~\ref{sec:default}--\ref{sec:switch} answer the three questions of Sec.~\ref{sec:introduction} in turn. Sec.~\ref{sec:carry} then analyzes failures and rollouts, and Sec.~\ref{sec:analysis_discussion} discusses what the results imply.
Tables~\ref{tab:match}--\ref{tab:unified} report averages across the three generalization levels of each suite; Sec.~\ref{sec:supp_perlevel} provides details.

\subsection{Default Following Behavior}
\label{sec:default}
\label{sec:read}
\label{sec:l0}

The six policies trained with the Match pairing follow the position by default (Table~\ref{tab:match}): they keep 93.7\% of their Match-test success in the Spatial-follow test ($\Ssp/\Sm$) but only 1.7\% in the Object-follow test ($\Sob/\Sm$). In every suite, the five \textit{end-to-end policies} succeed in the Spatial-follow test and score zero in the Object-follow test. The \textit{optimization-based policy} IMOP is the only one that succeeds in the Object-follow test in one suite (23.3\%, Suite 1), but it also prefers the position overall. The tasks themselves do not force this choice: the \textit{VLM agent-based policy} GPT-Policy, evaluated zero-shot, follows the object in all three suites, with 83.3--99.4\% in the Object-follow test and 0.0\% in the Spatial-follow test.


\textit{Why do trained policies default to following the position?} Under the Match pairing, both cues lead to the same target, so the demonstrated trajectory alone identifies it: a shortcut, i.e., a rule that solves the training pairs but fails once the test separates the two cues~\cite{geirhos2020shortcut}. The trajectory, recorded in the states and actions as end-effector poses with gripper commands, shows where the robot moves but not which object it handles, so a policy that takes this shortcut follows the position. For ICRT's Match model in Suite~1, removing the demonstrated actions at test time hurts most: Match success falls from 77.2\% to 21.1\%, against 42.2\% without the images and 77.8\% without the states (Sec.~\ref{sec:supp_streams}). ICRT thus relies most on the demonstrated actions.

\begin{table*}[t]
\centering
\caption{\textbf{Combining abilities in one model.} Success (\%) of models in the Object-follow and Spatial-follow tests, averaged over levels. Gray: the Match model of the same policy (Table~\ref{tab:match}). Bold: above the gray value. Average: mean over the three suites ($^{\dagger}$Suites~1 and~2); Mean: mean of the two tests. Suite~3 has no dual-demonstration runs. \textsc{Language}: the sentence names the target (ContextFlow) or the cue to follow (GPT-Policy). Details are in Sec.~\ref{sec:supp_results}.}

\label{tab:unified}
\label{tab:dual}
\footnotesize\setlength{\tabcolsep}{3.5pt}\renewcommand{\arraystretch}{1.08}
\begin{tabular}{@{}ll*{9}{r}@{}}
\toprule
 & & \multicolumn{2}{c}{Suite 1 Placement} & \multicolumn{2}{c}{Suite 2 Pouring} & \multicolumn{2}{c}{Suite 3 Insertion} & \multicolumn{2}{c}{Average} &  \\
\cmidrule(lr){3-4}\cmidrule(lr){5-6}\cmidrule(lr){7-8}\cmidrule(lr){9-10}
Signal & Policy & $\Ssp$ & $\Sob$ & $\Ssp$ & $\Sob$ & $\Ssp$ & $\Sob$ & $\Ssp$ & $\Sob$ & Mean \\
\midrule
\textsc{Mode token} & ICRT & 40.6\,\refc{(57.8)} & \textbf{8.3}\,\refc{(0.0)} & 33.3\,\refc{(66.7)} & \textbf{10.6}\,\refc{(0.0)} & \textbf{79.4}\,\refc{(77.8)} & \textbf{35.6}\,\refc{(0.0)} & 51.1\,\refc{(67.4)} & \textbf{18.1}\,\refc{(0.0)} & \textbf{34.6}\,\refc{(33.7)} \\
 & ICLR & 55.6\,\refc{(57.8)} & \textbf{0.6}\,\refc{(0.0)} & 28.9\,\refc{(66.7)} & \textbf{5.6}\,\refc{(0.0)} & 80.0\,\refc{(82.2)} & \textbf{40.6}\,\refc{(0.0)} & 54.8\,\refc{(68.9)} & \textbf{15.6}\,\refc{(0.0)} & \textbf{35.2}\,\refc{(34.4)} \\
 & BPP & 14.4\,\refc{(63.9)} & \textbf{14.4}\,\refc{(0.0)} & 66.7\,\refc{(71.7)} & \textbf{15.6}\,\refc{(0.0)} & 33.3\,\refc{(95.0)} & \textbf{33.3}\,\refc{(0.0)} & 38.1\,\refc{(76.9)} & \textbf{21.1}\,\refc{(0.0)} & 29.6\,\refc{(38.4)} \\
 & Instant-Fold & 15.6\,\refc{(54.4)} & \textbf{16.1}\,\refc{(0.0)} & 16.7\,\refc{(65.6)} & \textbf{8.9}\,\refc{(0.0)} & 20.6\,\refc{(57.8)} & \textbf{13.3}\,\refc{(0.0)} & 17.6\,\refc{(59.3)} & \textbf{12.8}\,\refc{(0.0)} & 15.2\,\refc{(29.6)} \\
\midrule
\textsc{Language} & ContextFlow & 56.7\,\refc{(60.6)} & \textbf{57.8}\,\refc{(0.0)} & 61.7\,\refc{(68.3)} & \textbf{60.6}\,\refc{(0.0)} & \textbf{87.2}\,\refc{(72.2)} & \textbf{86.7}\,\refc{(0.0)} & \textbf{68.5}\,\refc{(67.0)} & \textbf{68.3}\,\refc{(0.0)} & \textbf{68.4}\,\refc{(33.5)} \\
 & GPT-Policy & 2.8 & 99.4 & 60.6 & 79.4 & 99.4 & 98.9 & 54.3 & 92.6 & 73.4 \\
\midrule
\textsc{Dual} & ICRT & \textbf{58.1}\,\refc{(57.8)} & \textbf{20.8}\,\refc{(0.0)} & 42.2\,\refc{(66.7)} & \textbf{10.6}\,\refc{(0.0)} & / & / & 50.2$^{\dagger}$\,\refc{(62.2)} & \textbf{15.7}$^{\dagger}$\,\refc{(0.0)} & \textbf{32.9}$^{\dagger}$\,\refc{(31.1)} \\
\textsc{demonstrations} & BPP & 54.2\,\refc{(63.9)} & \textbf{20.4}\,\refc{(0.0)} & 66.7\,\refc{(71.7)} & \textbf{22.2}\,\refc{(0.0)} & / & / & 60.4$^{\dagger}$\,\refc{(67.8)} & \textbf{21.3}$^{\dagger}$\,\refc{(0.0)} & \textbf{40.9}$^{\dagger}$\,\refc{(33.9)} \\
\bottomrule
\end{tabular}
\end{table*}

\subsection{Pairing Changes Behavior}
\label{sec:induce}
\label{sec:pairings}
\label{sec:l1}

If the Match pairing causes the default, changing the pairing should change it. We test this by re-pairing the same recorded episodes with the Spatial and Object pairings (Fig.~\ref{fig:pairing}a), training the Spatial and Object specialists, and evaluating each specialist in all three tests (Table~\ref{tab:follow}).

\paragraph{Impact of the training pairing.} 
The training pairing determines the behavior of all six policies. Each Spatial specialist scores higher in the Spatial-follow test than in the Object-follow test, and each Object specialist shows the reverse. This contrast arises without changing the recorded episodes or the architectures, so re-pairing alone produces it: measured against the Match models' Match-test success, Object-follow success rises from 1.7\% to 34.2\%. Following the object is much harder to learn than following the position for the end-to-end policies. In every suite, their Object specialists score lower in the Object-follow test than their Spatial specialists in the Spatial-follow test (bold cells in Table~\ref{tab:follow}), 19.6\% against 68.4\% on average. Only IMOP's Object specialist reaches the level of its Spatial specialist, in Suites~1 and~2. Sec.~\ref{sec:carry} examines where this gap comes from.

\begin{figure}[t]
\centering
\includegraphics[width=\linewidth]{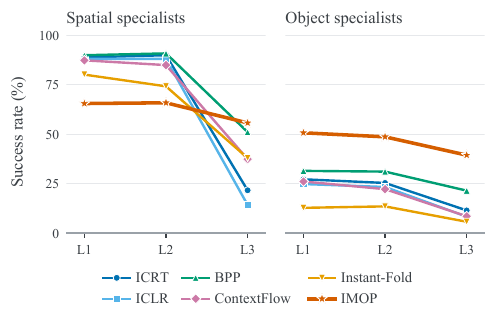}%
\caption{\textbf{How the policies generalize.} Success (\%) per level of the Spatial specialists (Spatial-follow test, left) and the Object specialists (Object-follow test, right), averaged over three suites and three runs ($n = 180$ per level and run). Per-suite numbers with std are in Table~\ref{tab:perlevel_spec}.}
\label{fig:reach}
\end{figure}

\paragraph{Generalization across levels.} Fig.~\ref{fig:reach} shows whether the two abilities hold beyond the training conditions, at the three generalization levels of \benchname{} (Fig.~\ref{fig:overview}). For the end-to-end policies, both abilities carry over to L2 but drop at L3: their Spatial specialists keep 39.3\% of their L1 success on average, from 4.1\% in Suite~2 to 65.9\% in Suite~3. Their Object specialists also lose success at L3, from a lower start. The optimization-based policy IMOP keeps most of its success at L3. Its Spatial specialist underperforms the end-to-end policies at L1 and L2 but performs better at L3 on average, owing to its ability to generalize to unseen routes. In Suite~2, where L3 uses unseen routes, IMOP completes 50.6\% and 56.1\% of them with its Spatial and Object specialists, whereas the other five policies complete at most 11.7\% with their Spatial specialists and none with their Object specialists.

\subsection{Combining Both Abilities}
\label{sec:switch}
\label{sec:change}
\label{sec:l2}
\label{sec:l4}

Re-pairing yields one specialist per cue. Can one model hold both abilities and follow whichever cue it is told to? We call such a model a \textit{unified model} and test three signals that tell it what to follow: an extra input (a mode token), a sentence (language), and a second demonstration (dual demonstrations; see Table~\ref{tab:unified}). The Match model of the same policy (gray in Table~\ref{tab:unified}) is the reference: it shows what a signal adds in the Object-follow test and whether it costs Spatial-follow success.

\paragraph{Mode token.} A mode token can give one model both abilities, but it does not do so for every policy and can reduce overall performance. It is an extra input in the context that indicates whether to follow the object or the position. We train a unified model of each policy (ICRT, ICLR, BPP, and Instant-Fold) in each suite on both Spatial and Object pairs, sampling a pair at random together with its mode token. With the token, these models show nonzero success in both the Spatial-follow and Object-follow tests (Table~\ref{tab:unified}), whereas their Match models score zero in the Object-follow test. Averaged over the suites and the two tests (Mean column), the unified ICRT and ICLR are on par with their Match models, while BPP and Instant-Fold fall below theirs. 
Only three of the twelve models reach both of their specialists (details in Sec.~\ref{sec:supp_token}).

\paragraph{Language.} Language can complement demonstrations by telling the policy what to follow. ContextFlow takes a sentence along with the demonstration. Its specialists receive the fixed sentence ``do the same as the demonstration'', so only the pairing indicates what to follow. In contrast, its unified model is trained on both Spatial and Object pairs and receives a task description that specifies the target instead of the fixed sentence. For example, in Suite~3, it receives ``insert the plug into the cyan socket at the top''. With the description, ContextFlow succeeds in both tests in every suite and its Mean is 68.4\%, against 33.5\% for its Match model. In the Object-follow test, it reaches 68.3\% on average (Table~\ref{tab:unified}), against 19.0\% for its Object specialist (Table~\ref{tab:follow}). The description directly specifies the target, reducing ambiguity in what to follow; the model still needs the demonstration to complete the task (Sec.~\ref{sec:supp_contextflow}).
Similarly, GPT-Policy, instructed in one sentence which cue to follow, succeeds in both tests except for Spatial-follow in Suite~1, which a description of the slot positions fixes (36/36; Sec.~\ref{sec:supp_policies}).

\paragraph{Dual demonstrations.} The demonstrations themselves can tell the policy what to follow, without an extra input. The third signal uses two demonstrations to indicate what the model should follow. The context holds two demonstrations $(o_1, p_1)$ and $(o_2, p_2)$ instead of one, and the cue they share is the one to follow: $o_1 = o_2$ with $p_1 \neq p_2$ points to the object, and $o_1 \neq o_2$ with $p_1 = p_2$ points to the position. We train ICRT and BPP on the three pairings with two demonstrations per target, and test them with two demonstrations built the same way in Suites~1 and~2.\footnote{We exclude Suite~3 because it has only three sockets. Two demonstrations leave only one free socket. A policy that simply avoids the demonstrated positions could also succeed. The test therefore cannot distinguish it from a policy that follows the object.} Both BPP and ICRT show nonzero success in the Spatial-follow and Object-follow tests. 
Their Mean is 1.8 points (ICRT) and 7.0 points (BPP) above that of their Match models (Mean column of Table~\ref{tab:unified}).

Together, these results show that one model can hold both abilities when a signal tells it what to follow.

\begin{figure}[t]
\centering
\includegraphics[width=0.95\linewidth]{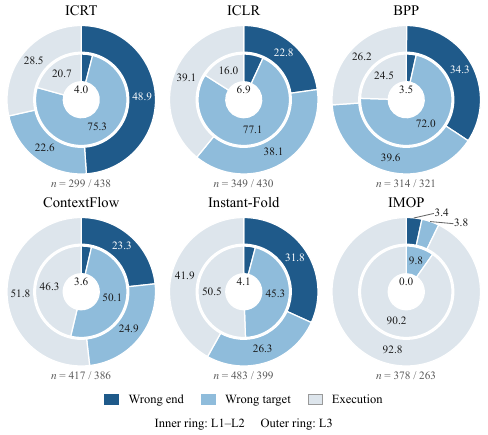}%
\caption{\textbf{Failure case analysis.} Share (\%) of each failure class among a policy's failed rollouts at L1--L2 (inner ring) and L3 (outer ring), first training run; $n$: number of failures among 1,080 rollouts per policy at L1--L2 and 540 at L3. A rollout is classed by the first thing that goes wrong; examples are in Sec.~\ref{sec:supp_examples}.}
\label{fig:failure}
\end{figure}

\begin{figure}[t]
\centering
\includegraphics[width=\linewidth]{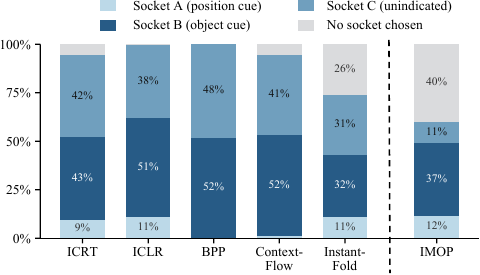}
\caption{\textbf{Socket choices of the Object specialists in the Object-follow test} (Suite~3). 
The five end-to-end policies avoid Socket~A (demonstrated position) but choose Socket~C (neither cue) in 31--48\% of the rollouts; IMOP prefers Socket~B (demonstrated color, correct).
}
\label{fig:socket_choice}
\end{figure}

\subsection{Failure Analysis}
\label{sec:carry}
\label{sec:l3}
\label{sec:l3b}
\label{sec:rest}
\label{sec:l1b}

We further analyze the policies' behavior in three steps: how they fail, what the Object specialists follow, and where they take the target position from.

\paragraph{Failure case analysis.}
Fig.~\ref{fig:failure} covers the Match models and the specialists, each in the test that matches its pairing. We group each failed rollout at L1--L2 and L3 by its first error: \emph{wrong target} (wrong object or position), \emph{wrong end} (right object, wrong end point), or \emph{execution failure} (any other failure, mostly a failed grasp or insertion). At L1 and L2, wrong targets make up 61.7\% of the failures of the end-to-end policies combined, and are the most common class for each of them except Instant-Fold.
At L3, wrong ends rise to 22.8--48.9\% of the failures of the end-to-end policies, from at most 6.9\% at L1 and L2: these policies take the right object and then repeat a motion from training. Execution failures dominate for the optimization-based policy IMOP (over 90\% of its failures): it selects the right target but fails in execution.

\paragraph{What the Object specialists follow.}
We next examine whether the Object specialists follow the object. Table~\ref{tab:follow} also reports each specialist under the Match test, where the demonstration shares both cues with the target, so a specialist that follows either cue should succeed. The Spatial specialists do, but the Object specialists of the end-to-end policies do not: they average only 4.9\% (gray column of Table~\ref{tab:follow}), below their 19.6\% in the Object-follow test. A possible reason is that the policies learn another shortcut. Since the target in Object pairs is never at the demonstrated position, a policy can partially succeed by simply avoiding that position, which fails under the Match test. Fig.~\ref{fig:socket_choice} supports this with the socket choices in Suite~3: Socket~A is the demonstrated position, Socket~B has the demonstrated color, and Socket~C is indicated by neither cue. There, the end-to-end policies learn to avoid the demonstrated position rather than to follow the object: these specialists rarely choose A (at most 11\%), but choose B (32--52\%) about as often as C (31--48\%). IMOP is the exception: it succeeds under the Match test in Suites~1 and~2 and clearly prefers B over C (37\% vs.\ 11\%). Its action comes from matching the demonstration to the target scene (Sec.~\ref{sec:models}) rather than from a learned positional prior. Sec.~\ref{sec:supp_choice} reports the choices in all three suites: the end-to-end Object specialists choose the demonstrated object about as often as chance or less often, whereas IMOP chooses it more often than chance in every suite.

\begin{figure}[t]
\centering
\includegraphics[width=0.98\columnwidth]{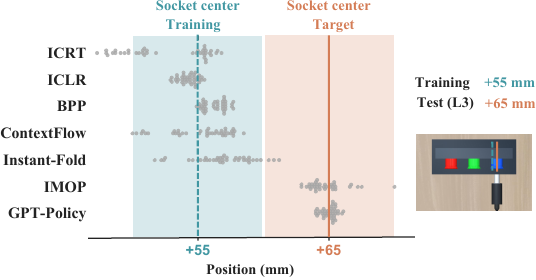}
\caption{\textbf{End-to-end policies aim at training positions} (Spatial specialists and GPT-Policy, Suite~3, L3). At L3, the outer sockets move from 55\,mm (training, dashed) to 65\,mm (target, solid) from the center. Each dot is one rollout's aim position. Right: test scene.}

\label{fig:aim_rollouts}
\end{figure}

\paragraph{Rollout visualization.}
Rollouts show where a policy takes its target position from, which success rates do not.
We record where each Spatial specialist aims the plug before contact at L3 of Suite~3 (Fig.~\ref{fig:aim_rollouts}).
At L3, the outer sockets sit 10\,mm farther from the center than in training, and the demonstration shows this new position. The end-to-end policies aim at the socket position seen in training in 93.0\% of their rollouts, whereas IMOP aims at the position shown in the demonstration in 90.0\%. The end-to-end policies thus take the position from training rather than from the demonstration, while IMOP takes it from the demonstration through the alignment; its failures at L3 are mostly in execution (Fig.~\ref{fig:failure}). Among the end-to-end policies, ICRT and ICLR stay closest to the training position, while BPP, ContextFlow, and Instant-Fold aim slightly closer to the target position. GPT-Policy aims at the actual center of the socket it selects in every rollout.

\subsection{Discussion}\label{sec:analysis_discussion}
\paragraph{End-to-end vs.\ optimization-based policies.} The analysis on \benchname{} shows discrepancies between end-to-end and optimization-based policies.
Both kinds of policy prefer the position by default (Sec.~\ref{sec:default}), but they differ when the position is unseen: the end-to-end policies tend to go to a position seen in training, whereas IMOP goes to the position shown in the demonstration (Fig.~\ref{fig:aim_rollouts}). 
The two kinds produce their actions differently. The end-to-end policies predict them with a network trained on our suites, whereas IMOP computes them by aligning the demonstration to the target scene (Sec.~\ref{sec:models}). 
For the same reason, IMOP is the only policy that completes about half of the unseen routes of Suite~2 (Sec.~\ref{sec:induce}).
The contrast exposes a limitation of each kind: the end-to-end policies reuse behaviors seen in training when the test differs from the training conditions, whereas IMOP fails mostly in execution (Fig.~\ref{fig:failure}) and loses success on unseen shapes (Sec.~\ref{sec:supp_perlevel}).

\paragraph{Does the policy learn from the demonstration?} Studies of in-context learning in language models separate two uses of the examples: recognizing a task learned in training, and learning a new task from them~\cite{min2022rethinking,pan2023what}. On \benchname{}, the policies we test mostly do the first. They do use the demonstration: with an empty context, their success falls far below that with a demonstration (Sec.~\ref{sec:supp_empty}), and within the training conditions, the demonstration selects which trained behavior they execute. But at L3 under the Match test, where the demonstration shows exactly the motion the target needs, the end-to-end policies lose more than half of their success, and on the unseen routes of Suite~2 nearly all of it (Sec.~\ref{sec:supp_perlevel}). 
IMOP, which keeps most of its success on these routes, builds the correspondence between the demonstration and the target scene into its architecture. This suggests a direction for future policies: combining this correspondence with the learned execution of the end-to-end policies.

\section{Conclusion}
\label{sec:discussion}
\label{sec:conclusion}

In this paper, we study which cue, the object or its position, an ICIL policy follows from its demonstration. To study this, we build \benchname{}, whose Object-follow and Spatial-follow tests give demonstrations that share only the object or only the position with the target scene, on placement, pouring, and insertion at three generalization levels. With \benchname{}, we find that policies trained on pairs that share both cues tend to follow the position. 
We further find that (1) re-pairing the same recorded episodes changes this behavior: the end-to-end policies then at most avoid the demonstrated position, whereas IMOP follows the object; (2) one model can hold both abilities when a signal tells it what to follow; and (3) end-to-end policies tend to reuse behaviors seen in training, whereas the optimization-based policy IMOP takes its target from the demonstration, suggesting distinct underlying implementations of in-context learning.
Analysis on \benchname{} represents a step toward building the next generation of ICIL policies and benchmarks.

\textbf{Limitations.} We study only the object and its position, in simulated tasks that let the two cues vary independently; other cues and tasks that are hard to describe in words are natural extensions. In every suite, grasping comes first, so following the grasped object is confounded with following the first object touched. How to make a policy genuinely follow the object also remains open, e.g., through correspondence in the architecture~\cite{zhang2024imop,dipalo2024dinobot} or in the training objective~\cite{florence2018dense}. Further limitations are discussed in Sec.~\ref{sec:supp_limits}.

\section*{Acknowledgements}
We thank Prof.\ Yao Mu for valuable suggestions on this work.
This work was supported by the National Research Foundation of Korea (NRF) grant funded by the Korean government (MSIT) under the project ``Development of Risk-Enhanced Continual Learning for Embodied Intelligence in Long-Tail Environments'' (Grant No.~RS-2026-25595451), the Large-scale Convergence Research Institute Program of KAIST (No.~N10260180), and by the Korea Institute of Science and Technology Information (KISTI) R\&D program through the joint research project ``Development of the Next-Generation Integrated Wired/Wireless Communication Gateway (X-Gateway).''

{\small
\bibliographystyle{ieeenat_fullname}
\bibliography{references}

@inproceedings{xie2022explanation,
  title     = {An Explanation of In-context Learning as Implicit {B}ayesian Inference},
  author    = {Xie, Sang Michael and Raghunathan, Aditi and Liang, Percy and Ma, Tengyu},
  booktitle = {ICLR},
  year      = {2022},
}

@inproceedings{fei2025libero,
  title     = {{LIBERO-Plus}: A Progressive Robustness Benchmark for Visual-Language-Action Models},
  author    = {Fei, Senyu and Wang, Siyin and Shi, Junhao and Dai, Zihao and Cai, Jikun and Qian, Pengfang and Ji, Li and He, Xinzhe and Zhang, Shiduo and Fei, Zhaoye and Fu, Jinlan and Gong, Jingjing and Qiu, Xipeng},
  booktitle = {CVPR},
  year      = {2026},
  pages     = {38574--38583}
}

@inproceedings{min2022rethinking,
  title     = {Rethinking the Role of Demonstrations: What Makes In-Context Learning Work?},
    author = "Min, Sewon  and
      Lyu, Xinxi  and
      Holtzman, Ari  and
      Artetxe, Mikel  and
      Lewis, Mike  and
      Hajishirzi, Hannaneh  and
      Zettlemoyer, Luke",
    booktitle = "EMNLP",
    year = "2022",
    pages = "11048--11064"
}

@inproceedings{pan2023what,
  title     = {What In-Context Learning ``Learns'' In-Context: Disentangling Task Recognition and Task Learning},
    author = "Pan, Jane  and
      Gao, Tianyu  and
      Chen, Howard  and
      Chen, Danqi",
    booktitle = "ACL Findings",
    year = "2023",
    pages = "8298--8319"
}

@inproceedings{si2023measuring,
  title     = {Measuring Inductive Biases of In-Context Learning with Underspecified Demonstrations},
    author = "Si, Chenglei  and
      Friedman, Dan  and
      Joshi, Nitish  and
      Feng, Shi  and
      Chen, Danqi  and
      He, He",
    booktitle = "ACL",
    year = "2023",
    pages = "11289--11310"
}

@inproceedings{chan2022data,
 author = {Chan, Stephanie and Santoro, Adam and Lampinen, Andrew and Wang, Jane and Singh, Aaditya and Richemond, Pierre and McClelland, James and Hill, Felix},
 booktitle = {NeurIPS},
 pages = {18878--18891},
 title = {Data Distributional Properties Drive Emergent In-Context Learning in Transformers},
 volume = {35},
 year = {2022}
}

@article{argall2009survey,
  title   = {A Survey of Robot Learning from Demonstration},
  author  = {Argall, Brenna D. and Chernova, Sonia and Veloso, Manuela and Browning, Brett},
  journal = {Robotics and Autonomous Systems},
  volume  = {57},
  number  = {5},
  pages   = {469--483},
  year    = {2009}
}

@inproceedings{duan2017one,
  title={One-shot imitation learning},
 author = {Duan, Yan and Andrychowicz, Marcin and Stadie, Bradly and Ho, Jonathan and Schneider, Jonas and Sutskever, Ilya and Abbeel, Pieter and Zaremba, Wojciech},
 booktitle = {NeurIPS},
 volume = {30},
 year = {2017}
}

@inproceedings{ruoss2025lmact,
  title = 	 {{LMA}ct: A Benchmark for In-Context Imitation Learning with Long Multimodal Demonstrations},
  author =       {Ruoss, Anian and Pardo, Fabio and Chan, Harris and Li, Bonnie and Mnih, Volodymyr and Genewein, Tim},
  booktitle = 	 {ICML},
  pages = 	 {52303--52344},
  year = 	 {2025},
  volume = 	 {267},
  series = 	 {Proceedings of Machine Learning Research},
  month = 	 {13--19 Jul},
}

@inproceedings{finn2017one,
  title     = {One-Shot Visual Imitation Learning via Meta-Learning},
  author = 	 {Finn, Chelsea and Yu, Tianhe and Zhang, Tianhao and Abbeel, Pieter and Levine, Sergey},
  booktitle = 	 {CoRL},
  pages = 	 {357--368},
  year = 	 {2017},
  volume = 	 {78}
}

@inproceedings{zhang2024imop,
    AUTHOR    = {Xinyu Zhang AND Abdeslam Boularias}, 
    TITLE     = {One-Shot Imitation Learning with Invariance Matching for Robotic Manipulation}, 
    BOOKTITLE = {RSS}, 
    YEAR      = {2024}, 
}

@inproceedings{fu2024icrt,
  author={Fu, Max and Huang, Huang and Datta, Gaurav and Chen, Lawrence Yunliang and Panitch, Will and Liu, Fangchen and Li, Hui and Goldberg, Ken},
  booktitle={ICRA}, 
  title={{ICRT}: In-Context Imitation Learning via Next-Token Prediction}, 
  year={2025},
  pages={5937-5944},
  }

@inproceedings{vosylius2025instant,
  title     = {{Instant Policy}: In-Context Imitation Learning via Graph Diffusion},
  author    = {Vosylius, Vitalis and Johns, Edward},
  booktitle = {ICLR},
  year      = {2025}
}

@inproceedings{sridhar2025ricl,
  title     = {{RICL}: Adding In-Context Adaptability to Pre-Trained Vision-Language-Action Models},
  author =       {Sridhar, Kaustubh and Dutta, Souradeep and Jayaraman, Dinesh and Lee, Insup},
  booktitle = 	 {CoRL},
  pages = 	 {5022--5038},
  year = 	 {2025},
  volume = 	 {305},
}

@inproceedings{yoo2025robossm,
  title     = {{RoboSSM}: Scalable In-Context Imitation Learning via State-Space Models},
  author    = {Yoo, Youngju and Hu, Jiaheng and Zhu, Yifeng and Liu, Bo and Liu, Qiang and Mart{\'i}n-Mart{\'i}n, Roberto and Stone, Peter},
  booktitle = {IROS},
  year      = {2026}
}

@article{patel2026behavior,
      title={What Enables In-Context Behavior Prompting for Manipulation?}, 
      author={Austin Patel and Ben Pekarek and Joel Enrique Castro Hernandez and Shuran Song},
      journal = {arXiv preprint arXiv:2606.30457},
      year={2026}
}

@inproceedings{nguyen2026iclr,
  title     = {{ICLR}: In-Context Imitation Learning with Visual Reasoning},
  author    = {Nguyen, Toan and Yuan, Weiduo and Wei, Songlin and Li, Hui and Seita, Daniel and Wang, Yue},
  booktitle = {IROS},
  year      = {2026}
}

@inproceedings{dehaan2019causal,
 author = {de Haan, Pim and Jayaraman, Dinesh and Levine, Sergey},
 booktitle = {NeurIPS},
 editor = {H. Wallach and H. Larochelle and A. Beygelzimer and F. d\textquotesingle Alch\'{e}-Buc and E. Fox and R. Garnett},
 title = {Causal Confusion in Imitation Learning},
 volume = {32},
 year = {2019}
}

@inproceedings{liu2023libero,
  title     = {{LIBERO}: Benchmarking Knowledge Transfer for Lifelong Robot Learning},
 author = {Liu, Bo and Zhu, Yifeng and Gao, Chongkai and Feng, Yihao and Liu, Qiang and Zhu, Yuke and Stone, Peter},
 booktitle = {NeurIPS},
 pages = {44776--44791},
 volume = {36},
 year = {2023}
}

@inproceedings{black2024pi0,
  title     = {{$\pi_0$}: A Vision-Language-Action Flow Model for General Robot Control},
  author    = {Black, Kevin and Brown, Noah and Driess, Danny and Esmail, Adnan and Equi, Michael and Finn, Chelsea and Fusai, Niccolo and Groom, Lachy and Hausman, Karol and Ichter, Brian and others},
  booktitle = {RSS},
  year      = {2025}
}

@article{zhou2025liberopro,
  title   = {{LIBERO-PRO}: Towards Robust and Fair Evaluation of Vision-Language-Action Models Beyond Memorization},
  author  = {Zhou, Xueyang and Xu, Yangming and Tie, Guiyao and Chen, Yongchao and Zhang, Guowen and Chu, Duanfeng and Zhou, Pan and Sun, Lichao},
  journal = {arXiv preprint arXiv:2510.03827},
  year    = {2025}
}

@inproceedings{jiang2023vima,
  title = 	 {{VIMA}: Robot Manipulation with Multimodal Prompts},
  author =       {Jiang, Yunfan and Gupta, Agrim and Zhang, Zichen and Wang, Guanzhi and Dou, Yongqiang and Chen, Yanjun and Fei-Fei, Li and Anandkumar, Anima and Zhu, Yuke and Fan, Linxi},
  booktitle = 	 {ICML},
  pages = 	 {14975--15022},
  year = 	 {2023},
  volume = 	 {202}
}

@inproceedings{zhou2026imitator,
  title     = {The Imitator Game: Benchmarking Robot Imitative Ability Beyond Action Prediction},
  author    = {Zhou, Xunzhe and Cai, Yiyang and Wang, Fengyi and Ju, Ran and Ren, Hanxiang and Liu, Ruizhe and Zhang, Yu and Luo, Qian and Chen, Feng and Zhou, Pei and Ma, Yi and Yang, Yanchao},
  booktitle = {CoRL},
  year      = {2026}
}

@article{fan2026vical,
  title = {{V-ICAL Bench}: Evaluating Video In-Context Learning for Multimodal Agents in Interactive Environments},
  author = {Fan, Ziqian and Xu, Shibo and Li, Junjie and Zhao, Xiangyu and Ding, Shengyuan and Yang, Yifan and Yang, Zhenjie and Duan, Haodong and Zhou, Yue and Zhong, Zhihang and Yang, Xue},
  journal = {arXiv preprint arXiv:2609.15683},
  year = {2026}
}

@inproceedings{jiang2026benchmarking,
  title     = {What Are We Actually Benchmarking in Robot Manipulation?},
  author    = {Jiang, Tianchong and Tan, Xiangshan and Wheeler, Samuel and Sun, Luzhe and Ayalew, Tewodros W. and Walter, Matthew},
  booktitle = {CoRL},
  year      = {2026}
}

@inproceedings{qian2026synthicl,
  title     = {{SynthICL}: Scalable In-context Imitation Learning with Synthetic Data},
  author    = {Qian, Cheng and Fan, Ruomeng and Ren, Yifei and Wang, Yilong and Johns, Edward},
  booktitle = {CoRL},
  year      = {2026}
}

@inproceedings{huang2026mint,
    AUTHOR    = {Renming Huang AND Chendong Zeng AND Wenjing Tang AND Jintian Cai AND Cewu Lu AND Panpan Cai}, 
    TITLE     = {Mimic Intent, Not Just Trajectories}, 
    BOOKTITLE = {RSS}, 
    YEAR      = {2026}
}

@inproceedings{ding2026contextflow,
  title     = {{ContextFlow}: In-Context Flow Matching for Robot Manipulation},
  author    = {Ding, Jian and Dai, Xianjie and Herzig, Roei and Hroub, Nussair and Mai, Jinjie and Dai, Dengxin and Ghanem, Bernard and Elhoseiny, Mohamed},
  booktitle = {ECCV},
  pages     = {277--294},
  year      = {2026}
}

@article{cheng2026gptpolicy,
  title   = {In-Context Robot Learning with {VLM} Agents},
  author  = {Cheng, Dongzhou and Yi, Taoran and Fang, Ye and Zhang, Xingwu and Feng, Fan and Li, Yixuan and Zhuang, Gengxiong and Wang, Rongze and Yang, Shuai and Song, Wei and Xue, Weizhi and Wu, Minyan and Gui, Jie and Wang, Jiaqi and Wu, Tong},
  journal = {arXiv preprint arXiv:2609.19138},
  year    = {2026}
}

@inproceedings{raventos2023pretraining,
  title     = {Pretraining task diversity and the emergence of non-{B}ayesian in-context learning for regression},
  author    = {Ravent{\'o}s, Allan and Paul, Mansheej and Chen, Feng and Ganguli, Surya},
  booktitle = {NeurIPS},
  volume    = {36},
  year      = {2023}
}

@inproceedings{wang2026instantfold,
  title     = {{Instant-Fold}: In-Context Imitation Learning for Deformable Object Manipulation},
  author    = {Wang, Yilong and Qian, Cheng and Johns, Edward},
  booktitle = {CoRL},
  year      = {2026}
}

@article{zhou2026zerowam,
  title   = {{Zero-WAM}: In-Context World-Action Modeling from Human Videos for Open-Ended Task Generalization},
  author  = {Zhou, Jiaming and Zhang, Qihang and Xu, Gangwei and Fan, Cunxin and Zhao, Yujie and Wang, Ruilin and Luo, Yiming and Yang, Shuai and Zhu, Xing and Shen, Yujun and Liang, Junwei and Xu, Yinghao},
  journal = {arXiv preprint arXiv:2608.26103},
  year    = {2026}
}

@misc{skild2026s1,
  author       = {{Skild AI}},
  title        = {Introducing {S1}: In-Context Learning for Robotics},
  howpublished = {\url{https://skild.ai/blogs/s1}},
  year         = {2026},
  month        = aug,
  note         = {Blog post}
}

@inproceedings{feng2026wamttt,
  title   = {{WAM-TTT}: Steering World-Action Models by Watching Human Play at Test Time},
  author    = {Feng, Yusen and Han, Bingchen and Lyu, Jiangran and Liu, Kai and Zheng, Yixin and Wan, Yuxuan and Liu, Weiheng and Han, Sun and Li, Ruiqin and Zhang, Yulong and Liu, Fangfu and Shi, Xuesong and Liu, Libin and Wang, Yizhou and Zhang, Zhizheng and Wang, He},
  booktitle = {CoRL},
  year      = {2026}
}

@inproceedings{jiang2026robottt,
  title     = {{RoboTTT}: Context Scaling for Robot Policies},
  author    = {Jiang, Yunfan and Chebotar, Yevgen and Zheng, Ruijie and Hu, Fengyuan and Ge, Yunhao and Wu, Jimmy and Dai, Tianyuan and Reed, Scott and Fei-Fei, Li and Zhu, Yuke and Fan, Linxi},
  booktitle = {CoRL},
  year      = {2026}
}

@article{xu2026stellavla,
  title   = {{StellaVLA}: In-Context Structured Demonstration for Generalizable Vision-Language-Action Models},
  author  = {Xu, Siyu and Wang, Yunke and Wang, Zijian and Zhu, Dihao and Xia, Chenghao and Du, Chengbin and Liu, Daochang and Huang, Tao and Xu, Chang},
  journal = {arXiv preprint arXiv:2608.11671},
  year    = {2026}
}

@article{geirhos2020shortcut,
  title   = {Shortcut Learning in Deep Neural Networks},
  author  = {Geirhos, Robert and Jacobsen, J{\"o}rn-Henrik and Michaelis, Claudio and Zemel, Richard and Brendel, Wieland and Bethge, Matthias and Wichmann, Felix A.},
  journal = {Nature Machine Intelligence},
  volume  = {2},
  number  = {11},
  pages   = {665--673},
  year    = {2020}
}

@inproceedings{dipalo2024dinobot,
  title={{DINOBot}: Robot manipulation via retrieval and alignment with vision foundation models},
  author={Di Palo, Norman and Johns, Edward},
  booktitle={ICRA}, 
  year={2024},
  pages={2798-2805},
  }

@inproceedings{florence2018dense,
  title = 	 {Dense Object Nets: Learning Dense Visual Object Descriptors By and For Robotic Manipulation},
  author =       {Florence, Peter R. and Manuelli, Lucas and Tedrake, Russ},
  booktitle = 	 {CoRL},
  pages = 	 {373--385},
  year = 	 {2018},
  editor = 	 {Billard, Aude and Dragan, Anca and Peters, Jan and Morimoto, Jun},
  volume = 	 {87}
}

@inproceedings{james2018task,
  title = 	 {Task-Embedded Control Networks for Few-Shot Imitation Learning},
  author =       {James, Stephen and Bloesch, Michael and Davison, Andrew J.},
  booktitle = 	 {CoRL},
  pages = 	 {783--795},
  year = 	 {2018},
  volume = 	 {87}
}

@inproceedings{dasari2020transformers,
  title={Transformers for one-shot visual imitation},
  author =       {Dasari, Sudeep and Gupta, Abhinav},
  booktitle = 	 {CoRL},
  pages = 	 {2071--2084},
  year = 	 {2021},
  editor = 	 {Kober, Jens and Ramos, Fabio and Tomlin, Claire},
  volume = 	 {155}
}

@inproceedings{dipalo2024keypoint,
    AUTHOR    = {Di Palo, Norman AND Johns, Edward}, 
    TITLE     = {Keypoint Action Tokens Enable In-Context Imitation Learning in Robotics}, 
    BOOKTITLE = {RSS}, 
    YEAR      = {2024}
}

@inproceedings{yin2025incontext,
  author={Yin, Yida and Wang, Zekai and Sharma, Yuvan and Niu, Dantong and Darrell, Trevor and Herzig, Roei},
  booktitle={ICRA}, 
  title={In-Context Learning Enables Robot Action Prediction in {LLMs}}, 
  year={2025},
  pages={8972-8979}
  }

@article{wei2023larger,
  title     = {Larger Language Models Do In-Context Learning Differently},
  author    = {Wei, Jerry and Wei, Jason and Tay, Yi and Tran, Dustin and Webson, Albert and Lu, Yifeng and Chen, Xinyun and Liu, Hanxiao and Huang, Da and Zhou, Denny and Ma, Tengyu},
  journal   = {arXiv preprint arXiv:2303.03846},
  year      = {2023}
}

@inproceedings{pumacay2024colosseum,
    AUTHOR    = {Wilbert Pumacay AND Ishika Singh AND Jiafei Duan AND Ranjay Krishna AND Jesse Thomason AND Dieter Fox}, 
    TITLE     = {{THE COLOSSEUM}: A Benchmark for Evaluating Generalization for Robotic Manipulation}, 
    BOOKTITLE = {RSS}, 
    YEAR      = {2024}
}

@inproceedings{fang2026vision,
  title = {When Vision Overrides Language: Evaluating and Mitigating Counterfactual Failures in {VLAs}},
      author={Yu Fang and Yuchun Feng and Dong Jing and Jiaqi Liu and Yue Yang and Zhenyu Wei and Daniel Szafir and Mingyu Ding},
      booktitle = {CoRL},
      year={2026}
}

@article{qian2026libero,
  title     = {{LIBERO-VIFO}: Benchmarking the Capability and Safety of Visual Cue Following in Vision-Language-Action Models},
  author    = {Qian, Zhengyan and Yan, Rui and Wang, Alex Jinpeng and Tang, Jinhui},
  journal   = {arXiv preprint arXiv:2608.17600},
  year      = {2026}
}

@article{fu2025crossmae,
  title     = {Rethinking Patch Dependence for Masked Autoencoders},
  author    = {Fu, Letian and Lian, Long and Wang, Renhao and Shi, Baifeng and Wang, Xudong and Yala, Adam and Darrell, Trevor and Efros, Alexei A. and Goldberg, Ken},
  journal   = {TMLR},
  year      = {2025}
}

@inproceedings{radford2021clip,
  title     = {Learning Transferable Visual Models From Natural Language Supervision},
  author    = {Radford, Alec and Kim, Jong Wook and Hallacy, Chris and Ramesh, Aditya and Goh, Gabriel and Agarwal, Sandhini and Sastry, Girish and Askell, Amanda and Mishkin, Pamela and Clark, Jack and Krueger, Gretchen and Sutskever, Ilya},
  booktitle = {ICML},
  pages     = {8748--8763},
  year      = {2021}
}

@inproceedings{zhai2023siglip,
  title     = {Sigmoid Loss for Language Image Pre-Training},
  author    = {Zhai, Xiaohua and Mustafa, Basil and Kolesnikov, Alexander and Beyer, Lucas},
  booktitle = {ICCV},
  pages     = {11941--11952},
  year      = {2023}
}

@article{simeoni2025dinov3,
  title     = {{DINOv3}},
  author    = {Sim{\'e}oni, Oriane and Vo, Huy V. and Seitzer, Maximilian and Baldassarre, Federico and Oquab, Maxime and Jose, Cijo and Khalidov, Vasil and Szafraniec, Marc and Yi, Seungeun and Ramamonjisoa, Micha{\"e}l and others},
  journal   = {arXiv preprint arXiv:2508.10104},
  year      = {2025}
}

@inproceedings{hu2022lora,
  title     = {{LoRA}: Low-Rank Adaptation of Large Language Models},
  author    = {Hu, Edward J. and Shen, Yelong and Wallis, Phillip and Allen-Zhu, Zeyuan and Li, Yuanzhi and Wang, Shean and Wang, Lu and Chen, Weizhu},
  booktitle = {ICLR},
  year      = {2022}
}

@inproceedings{todorov2012mujoco,
  title     = {{MuJoCo}: A Physics Engine for Model-Based Control},
  author    = {Todorov, Emanuel and Erez, Tom and Tassa, Yuval},
  booktitle = {IROS},
  pages     = {5026--5033},
  year      = {2012}
}

@article{zhu2020robosuite,
  title     = {{robosuite}: A Modular Simulation Framework and Benchmark for Robot Learning},
  author    = {Zhu, Yuke and Wong, Josiah and Mandlekar, Ajay and Mart{\'i}n-Mart{\'i}n, Roberto and Joshi, Abhishek and Lin, Kevin and Maddukuri, Abhiram and Nasiriany, Soroush and Zhu, Yifeng},
  journal   = {arXiv preprint arXiv:2009.12293},
  year      = {2020}
}
}

\clearpage
\appendix
\setcounter{table}{0}\setcounter{figure}{0}
\renewcommand{\thetable}{S\arabic{table}}\renewcommand{\thefigure}{S\arabic{figure}}
\renewcommand{\theHtable}{S\arabic{table}}\renewcommand{\theHfigure}{S\arabic{figure}}%
\renewcommand{\topfraction}{0.95}\renewcommand{\dbltopfraction}{0.85}\renewcommand{\textfraction}{0.05}
\renewcommand{\floatpagefraction}{0.85}\renewcommand{\dblfloatpagefraction}{0.85}
\setcounter{topnumber}{4}\setcounter{dbltopnumber}{4}\setcounter{totalnumber}{6}
\twocolumn[{%
 \centering
 \Large
 \textbf{\thetitle}\\
 \vspace{0.5em}Supplementary Material \\
 \vspace{1.0em}
 \normalsize
 \begin{minipage}{\textwidth}\makeatletter\def\@captype{figure}\makeatother
 \centering
 \includegraphics[width=\textwidth]{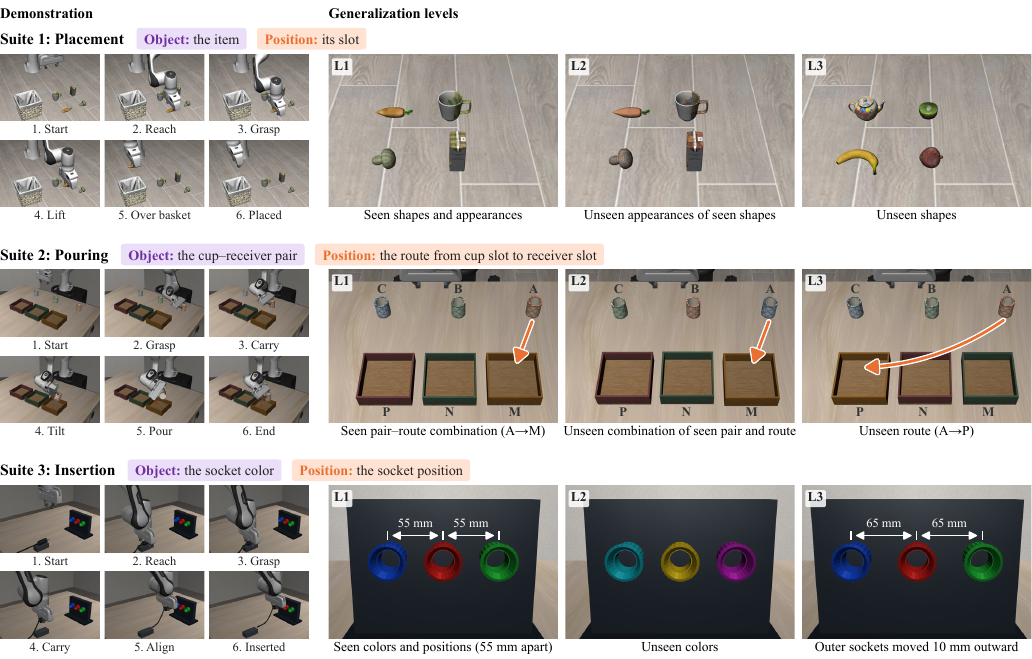}
 \caption{\textbf{Task suites.} A demonstration (six keyframes, left) and one target scene per level (right). Suite~2: cups at slots A--C and receivers at M--P; the arrow marks the route. Suite~3: L3 moves the outer sockets from 55 to 65\,mm from the middle.}
 \label{fig:splits}
\end{minipage}

 \vspace{1.2em}
}]
\label{sec:supplementary}

\titlecontents{section}[1.5em]{\addvspace{4pt}\bfseries}{\contentslabel{1.5em}}{}{\hfill\contentspage}
\titlecontents{subsection}[3.7em]{\addvspace{1pt}}{\contentslabel{2.2em}}{}{\titlerule*[0.6pc]{.}\contentspage}
\startcontents[supp]
\noindent{\large\textbf{Contents}}\par\vspace{2pt}
{\small\printcontents[supp]{}{1}{\setcounter{tocdepth}{2}}}
\vspace{6pt}

\section{Benchmark Details}
\label{sec:supp_bench}
This section describes the three suites, how we collect their data, the three generalization levels, and how we evaluate the policies. Fig.~\ref{fig:splits} shows a demonstration and one target scene per level for each suite.

\subsection{Task Suites}
All three suites are built on LIBERO~\cite{liu2023libero}. Each episode records two $256\times256$ RGB views, from a fixed scene camera and a wrist camera, and an eight-dimensional robot state. The robot is controlled with seven-dimensional operational-space actions at 10\,Hz. Instant-Fold and IMOP render their own RGB-D cameras from the simulator (Sec.~\ref{sec:supp_baselines}).

\paragraph{Suite 1: Placement.}
The robot takes one of four objects from its slot and places it in a basket. The object is the item, and the position is its slot. The task follows the pick-and-place setup of LIBERO-Object, with 42 object shapes in four appearances. A Match demonstration is a separately recorded episode with the same four objects: the target object stands at the same slot, and the other three stand at other slots. An Object-follow demonstration shows the same object at another slot. A Spatial-follow demonstration shows another object at the target's slot. A rollout succeeds if the first object that enters the basket within the step limit is the target.

\paragraph{Suite 2: Pouring.}
The robot lifts a cup and pours its candies into a receiver. A task is defined by the cup, the receiver, the slot the cup stands at (A, B, or C), and the slot the receiver stands at (M, N, or P). The object is the cup--receiver pair, and the position is the route from the cup's slot to the receiver's slot. An Object-follow demonstration keeps the pair and changes the route, a Spatial-follow demonstration keeps the route and changes the pair, and a Match demonstration keeps both. A rollout succeeds if most of the candies in the target cup reach the target receiver within the step limit, before another cup spills.

\paragraph{Suite 3: Insertion.}
The robot picks up a plug and inserts it into one of three color-coded sockets on an upright panel. The object is the socket color, and the position is where the socket is on the panel. An Object-follow demonstration shows the same color at another position. A Spatial-follow demonstration shows another color at the same position. A rollout succeeds if the first socket the plug enters within the step limit is the target socket.

\subsection{Data Collection}
\label{sec:supp_data}
All episodes are recorded in simulation. We read the object poses from the simulator and send delta end-effector pose commands at the 10\,Hz control rate.
In Suite~1, groups of four training objects are placed near the four slot centers and recorded in four arrangements, in which each object stands at each slot once (2,015 training episodes).
In Suite~2, each training combination of a cup--receiver pair and a route is recorded several times with small random shifts of the cups and receivers, and only successful recordings are kept (1,920 training episodes).
In Suite~3, the start pose of the plug varies slightly, and every recording succeeds (1,080 training episodes).
In every suite, each training target is paired with two to four demonstrations per pairing.

\subsection{Generalization Levels}
L1 uses the training objects and scenes. In Suite~1, it uses new groups of four training objects, recorded separately; in Suites~2 and~3, it uses the initial states of training episodes. L2 and L3 differ per suite.
In Suite~1, L2 shows seen shapes in unseen textures and colors, and L3 shows six shapes that are not in the training set.
In Suite~2, L2 combines a cup--receiver pair and a route that both appear in training, but never together. L3 uses three routes that are not in training (A$\to$P, B$\to$M, C$\to$N); their start and end slots still appear in training as parts of other routes.
In Suite~3, L2 shows unseen socket colors. L3 moves the two outer sockets 10\,mm outward, from 55 to 65\,mm away from the middle socket, which stays in place. In 40 of the 60 L3 rollouts, the target is one of the moved sockets.

\subsection{Evaluation Protocol}
Each model is trained on the recorded episodes of Sec.~\ref{sec:supp_data} and evaluated with 60 rollouts per test and level, that is, 180 rollouts per test and 540 per suite (144 per level and 432 per test for the dual-demonstration models in Suite~1). Each target scene is evaluated with three demonstrations, one for each test. The scene starts from the same recorded state and random seed in all three tests, so the tests differ only in the demonstration. All models receive the same demonstrations, and the context is cleared after each rollout. Models trained three times are evaluated on the same target scenes in every run.

\section{Implementation Details}

\label{sec:supp_baselines}
\subsection{Policies and Training}
\label{sec:supp_policies}
Each policy is trained with the same recipe in all suites; only the training data and pairs change. The Spatial and Object specialists are trained three times; Table~\ref{tab:perlevel_spec} gives the spread of the three runs. Every model is evaluated at its last checkpoint. All models except IMOP are trained in bfloat16 mixed precision. For each policy and suite, the Match, Spatial, and Object models differ only in which demonstration each target is paired with.
\begin{table*}[t]\centering
\caption{\textbf{Spatial and Object specialists per level.} Success (\%), mean and std over three training runs ($n=60$ per level and run). Bold: the test the specialist is trained for. Averaging the levels gives Table~\ref{tab:follow}; Fig.~\ref{fig:reach} averages the bold columns over the suites.}
\label{tab:perlevel_spec}
\footnotesize\setlength{\tabcolsep}{3.4pt}
\begin{tabular}{@{}ll*{3}{r}@{}p{6pt}@{}*{3}{r}@{}p{6pt}@{}*{3}{r}@{}}\toprule
 & & \multicolumn{3}{c}{$\Sm$} & & \multicolumn{3}{c}{$\Ssp$} & & \multicolumn{3}{c}{$\Sob$} \\
\cmidrule(lr){3-5}\cmidrule(lr){7-9}\cmidrule(l){11-13}
Pairing & Policy & L1 & L2 & L3 & & L1 & L2 & L3 & & L1 & L2 & L3 \\ \midrule
\multicolumn{13}{@{}l}{\textit{Suite~1 Placement}}\\
\textsc{Spatial} & ICRT & \refc{66.1}\sd{7.5} & \refc{69.4}\sd{2.5} & \refc{24.4}\sd{6.3} &  & \textbf{67.2}\sd{1.9} & \textbf{70.6}\sd{1.0} & \textbf{21.7}\sd{7.3} &  & \refc{0.0}\sd{0.0} & \refc{0.0}\sd{0.0} & \refc{0.0}\sd{0.0} \\
 & ICLR & \refc{66.1}\sd{4.2} & \refc{66.1}\sd{3.5} & \refc{8.9}\sd{5.4} &  & \textbf{64.4}\sd{6.7} & \textbf{65.0}\sd{2.9} & \textbf{8.9}\sd{9.8} &  & \refc{0.0}\sd{0.0} & \refc{0.0}\sd{0.0} & \refc{0.0}\sd{0.0} \\
 & BPP & \refc{73.9}\sd{5.1} & \refc{75.6}\sd{2.5} & \refc{67.8}\sd{4.2} &  & \textbf{71.7}\sd{5.8} & \textbf{74.4}\sd{2.5} & \textbf{59.4}\sd{4.2} &  & \refc{0.0}\sd{0.0} & \refc{0.0}\sd{0.0} & \refc{0.0}\sd{0.0} \\
 & ContextFlow & \refc{69.4}\sd{9.5} & \refc{74.4}\sd{5.4} & \refc{53.3}\sd{12.6} &  & \textbf{72.2}\sd{5.1} & \textbf{73.3}\sd{4.4} & \textbf{50.0}\sd{7.6} &  & \refc{0.0}\sd{0.0} & \refc{0.0}\sd{0.0} & \refc{0.0}\sd{0.0} \\
 & Instant-Fold & \refc{68.3}\sd{4.4} & \refc{65.0}\sd{7.6} & \refc{27.8}\sd{5.1} &  & \textbf{66.7}\sd{7.6} & \textbf{65.0}\sd{8.3} & \textbf{27.2}\sd{2.5} &  & \refc{0.0}\sd{0.0} & \refc{0.0}\sd{0.0} & \refc{0.0}\sd{0.0} \\
 & IMOP & \refc{95.0}\sd{2.9} & \refc{87.8}\sd{1.9} & \refc{48.9}\sd{2.5} &  & \textbf{69.4}\sd{2.5} & \textbf{67.8}\sd{1.0} & \textbf{46.1}\sd{2.5} &  & \refc{0.6}\sd{1.0} & \refc{0.0}\sd{0.0} & \refc{0.0}\sd{0.0} \\
\textsc{Object} & ICRT & \refc{0.0}\sd{0.0} & \refc{0.0}\sd{0.0} & \refc{0.0}\sd{0.0} &  & \refc{0.0}\sd{0.0} & \refc{0.0}\sd{0.0} & \refc{0.0}\sd{0.0} &  & \textbf{18.9}\sd{10.0} & \textbf{18.3}\sd{8.3} & \textbf{13.3}\sd{3.3} \\
 & ICLR & \refc{0.0}\sd{0.0} & \refc{0.0}\sd{0.0} & \refc{0.0}\sd{0.0} &  & \refc{0.0}\sd{0.0} & \refc{0.0}\sd{0.0} & \refc{0.0}\sd{0.0} &  & \textbf{4.4}\sd{7.7} & \textbf{5.6}\sd{9.6} & \textbf{2.8}\sd{4.8} \\
 & BPP & \refc{20.0}\sd{2.9} & \refc{17.8}\sd{1.0} & \refc{13.9}\sd{3.5} &  & \refc{18.3}\sd{1.7} & \refc{15.0}\sd{1.7} & \refc{13.9}\sd{4.2} &  & \textbf{19.4}\sd{1.0} & \textbf{16.7}\sd{1.7} & \textbf{15.6}\sd{5.1} \\
 & ContextFlow & \refc{7.8}\sd{1.9} & \refc{6.7}\sd{1.7} & \refc{5.0}\sd{1.7} &  & \refc{5.6}\sd{1.0} & \refc{8.3}\sd{2.9} & \refc{2.8}\sd{1.9} &  & \textbf{10.6}\sd{1.0} & \textbf{9.4}\sd{3.5} & \textbf{7.2}\sd{1.0} \\
 & Instant-Fold & \refc{7.2}\sd{1.0} & \refc{7.8}\sd{4.2} & \refc{3.9}\sd{1.0} &  & \refc{5.0}\sd{1.7} & \refc{6.7}\sd{1.7} & \refc{3.3}\sd{1.7} &  & \textbf{11.1}\sd{1.0} & \textbf{12.8}\sd{5.9} & \textbf{6.7}\sd{2.9} \\
 & IMOP & \refc{93.9}\sd{1.9} & \refc{85.0}\sd{4.4} & \refc{49.4}\sd{4.8} &  & \refc{0.0}\sd{0.0} & \refc{0.0}\sd{0.0} & \refc{0.0}\sd{0.0} &  & \textbf{91.1}\sd{4.2} & \textbf{86.7}\sd{1.7} & \textbf{57.2}\sd{1.9} \\
\addlinespace[3pt]
\multicolumn{13}{@{}l}{\textit{Suite~2 Pouring}}\\
\textsc{Spatial} & ICRT & \refc{100.0}\sd{0.0} & \refc{100.0}\sd{0.0} & \refc{0.0}\sd{0.0} &  & \textbf{100.0}\sd{0.0} & \textbf{100.0}\sd{0.0} & \textbf{0.0}\sd{0.0} &  & \refc{0.0}\sd{0.0} & \refc{0.0}\sd{0.0} & \refc{0.0}\sd{0.0} \\
 & ICLR & \refc{100.0}\sd{0.0} & \refc{98.9}\sd{1.0} & \refc{1.7}\sd{1.7} &  & \textbf{100.0}\sd{0.0} & \textbf{99.4}\sd{1.0} & \textbf{0.6}\sd{1.0} &  & \refc{0.0}\sd{0.0} & \refc{0.0}\sd{0.0} & \refc{0.0}\sd{0.0} \\
 & BPP & \refc{96.7}\sd{3.3} & \refc{98.9}\sd{1.0} & \refc{4.4}\sd{4.2} &  & \textbf{98.3}\sd{1.7} & \textbf{98.3}\sd{0.0} & \textbf{5.0}\sd{3.3} &  & \refc{0.0}\sd{0.0} & \refc{0.0}\sd{0.0} & \refc{0.0}\sd{0.0} \\
 & ContextFlow & \refc{93.9}\sd{4.2} & \refc{93.3}\sd{3.3} & \refc{3.9}\sd{6.7} &  & \textbf{95.6}\sd{3.5} & \textbf{91.7}\sd{1.7} & \textbf{2.8}\sd{4.8} &  & \refc{0.0}\sd{0.0} & \refc{0.0}\sd{0.0} & \refc{0.0}\sd{0.0} \\
 & Instant-Fold & \refc{99.4}\sd{1.0} & \refc{98.9}\sd{1.0} & \refc{11.1}\sd{19.2} &  & \textbf{99.4}\sd{1.0} & \textbf{99.4}\sd{1.0} & \textbf{11.7}\sd{20.2} &  & \refc{0.0}\sd{0.0} & \refc{0.0}\sd{0.0} & \refc{0.0}\sd{0.0} \\
 & IMOP & \refc{53.3}\sd{0.0} & \refc{53.3}\sd{1.7} & \refc{49.4}\sd{3.5} &  & \textbf{57.8}\sd{1.0} & \textbf{55.6}\sd{1.9} & \textbf{50.6}\sd{1.0} &  & \refc{0.0}\sd{0.0} & \refc{0.0}\sd{0.0} & \refc{0.0}\sd{0.0} \\
\textsc{Object} & ICRT & \refc{5.0}\sd{8.7} & \refc{6.1}\sd{9.2} & \refc{0.0}\sd{0.0} &  & \refc{5.6}\sd{9.6} & \refc{5.6}\sd{8.2} & \refc{0.0}\sd{0.0} &  & \textbf{21.1}\sd{3.8} & \textbf{20.0}\sd{3.3} & \textbf{0.0}\sd{0.0} \\
 & ICLR & \refc{8.3}\sd{5.8} & \refc{9.4}\sd{8.2} & \refc{0.0}\sd{0.0} &  & \refc{8.9}\sd{5.9} & \refc{10.0}\sd{6.7} & \refc{0.0}\sd{0.0} &  & \textbf{18.3}\sd{4.4} & \textbf{18.3}\sd{2.9} & \textbf{0.0}\sd{0.0} \\
 & BPP & \refc{1.7}\sd{1.7} & \refc{1.7}\sd{1.7} & \refc{0.0}\sd{0.0} &  & \refc{1.1}\sd{1.0} & \refc{1.7}\sd{1.7} & \refc{0.0}\sd{0.0} &  & \textbf{22.8}\sd{1.9} & \textbf{26.7}\sd{3.3} & \textbf{0.0}\sd{0.0} \\
 & ContextFlow & \refc{9.4}\sd{5.4} & \refc{8.9}\sd{6.3} & \refc{0.0}\sd{0.0} &  & \refc{8.9}\sd{6.7} & \refc{10.0}\sd{7.3} & \refc{0.0}\sd{0.0} &  & \textbf{27.2}\sd{2.5} & \textbf{15.6}\sd{5.9} & \textbf{0.0}\sd{0.0} \\
 & Instant-Fold & \refc{11.1}\sd{1.0} & \refc{15.6}\sd{1.9} & \refc{0.0}\sd{0.0} &  & \refc{11.1}\sd{2.5} & \refc{11.7}\sd{5.0} & \refc{0.0}\sd{0.0} &  & \textbf{13.3}\sd{1.7} & \textbf{14.4}\sd{3.5} & \textbf{0.0}\sd{0.0} \\
 & IMOP & \refc{53.9}\sd{1.0} & \refc{55.6}\sd{2.5} & \refc{48.9}\sd{1.0} &  & \refc{0.0}\sd{0.0} & \refc{0.0}\sd{0.0} & \refc{0.0}\sd{0.0} &  & \textbf{54.4}\sd{1.0} & \textbf{56.7}\sd{1.7} & \textbf{56.1}\sd{1.0} \\
\addlinespace[3pt]
\multicolumn{13}{@{}l}{\textit{Suite~3 Insertion}}\\
\textsc{Spatial} & ICRT & \refc{99.4}\sd{1.0} & \refc{100.0}\sd{0.0} & \refc{43.9}\sd{19.7} &  & \textbf{99.4}\sd{1.0} & \textbf{99.4}\sd{1.0} & \textbf{43.3}\sd{20.3} &  & \refc{0.0}\sd{0.0} & \refc{0.0}\sd{0.0} & \refc{0.0}\sd{0.0} \\
 & ICLR & \refc{100.0}\sd{0.0} & \refc{98.9}\sd{1.9} & \refc{33.3}\sd{0.0} &  & \textbf{100.0}\sd{0.0} & \textbf{100.0}\sd{0.0} & \textbf{33.3}\sd{0.0} &  & \refc{0.0}\sd{0.0} & \refc{0.0}\sd{0.0} & \refc{0.0}\sd{0.0} \\
 & BPP & \refc{100.0}\sd{0.0} & \refc{100.0}\sd{0.0} & \refc{88.9}\sd{3.8} &  & \textbf{100.0}\sd{0.0} & \textbf{100.0}\sd{0.0} & \textbf{88.9}\sd{3.8} &  & \refc{0.0}\sd{0.0} & \refc{0.0}\sd{0.0} & \refc{0.0}\sd{0.0} \\
 & ContextFlow & \refc{96.1}\sd{3.5} & \refc{93.9}\sd{9.2} & \refc{58.9}\sd{10.8} &  & \textbf{94.4}\sd{3.5} & \textbf{90.0}\sd{13.0} & \textbf{59.4}\sd{15.1} &  & \refc{0.0}\sd{0.0} & \refc{0.0}\sd{0.0} & \refc{0.0}\sd{0.0} \\
 & Instant-Fold & \refc{75.0}\sd{5.0} & \refc{59.4}\sd{6.3} & \refc{72.8}\sd{11.7} &  & \textbf{74.4}\sd{3.5} & \textbf{58.3}\sd{7.6} & \textbf{75.0}\sd{10.4} &  & \refc{0.0}\sd{0.0} & \refc{0.0}\sd{0.0} & \refc{0.0}\sd{0.0} \\
 & IMOP & \refc{65.6}\sd{1.9} & \refc{74.4}\sd{9.2} & \refc{70.6}\sd{11.3} &  & \textbf{69.4}\sd{7.7} & \textbf{74.4}\sd{5.9} & \textbf{70.6}\sd{14.2} &  & \refc{0.0}\sd{0.0} & \refc{0.0}\sd{0.0} & \refc{0.0}\sd{0.0} \\
\textsc{Object} & ICRT & \refc{8.3}\sd{14.4} & \refc{3.9}\sd{5.4} & \refc{0.6}\sd{1.0} &  & \refc{9.4}\sd{16.4} & \refc{2.8}\sd{4.8} & \refc{1.7}\sd{1.7} &  & \textbf{41.7}\sd{10.9} & \textbf{37.8}\sd{10.6} & \textbf{21.1}\sd{7.7} \\
 & ICLR & \refc{10.6}\sd{18.3} & \refc{10.6}\sd{18.3} & \refc{9.4}\sd{16.4} &  & \refc{10.6}\sd{16.9} & \refc{9.4}\sd{16.4} & \refc{9.4}\sd{16.4} &  & \textbf{51.7}\sd{14.2} & \textbf{46.1}\sd{11.3} & \textbf{22.2}\sd{15.1} \\
 & BPP & \refc{0.0}\sd{0.0} & \refc{0.0}\sd{0.0} & \refc{0.0}\sd{0.0} &  & \refc{0.0}\sd{0.0} & \refc{0.0}\sd{0.0} & \refc{0.0}\sd{0.0} &  & \textbf{52.2}\sd{1.0} & \textbf{50.0}\sd{0.0} & \textbf{48.9}\sd{4.2} \\
 & ContextFlow & \refc{0.6}\sd{1.0} & \refc{0.6}\sd{1.0} & \refc{0.6}\sd{1.0} &  & \refc{0.6}\sd{1.0} & \refc{0.0}\sd{0.0} & \refc{0.0}\sd{0.0} &  & \textbf{40.6}\sd{17.8} & \textbf{41.7}\sd{11.7} & \textbf{18.3}\sd{9.3} \\
 & Instant-Fold & \refc{3.3}\sd{2.9} & \refc{2.2}\sd{2.5} & \refc{2.2}\sd{2.5} &  & \refc{3.9}\sd{1.0} & \refc{2.8}\sd{1.0} & \refc{1.1}\sd{1.0} &  & \textbf{13.9}\sd{1.0} & \textbf{13.3}\sd{2.9} & \textbf{10.6}\sd{4.2} \\
 & IMOP & \refc{47.8}\sd{31.4} & \refc{35.6}\sd{21.8} & \refc{35.0}\sd{30.9} &  & \refc{0.0}\sd{0.0} & \refc{3.3}\sd{1.7} & \refc{0.6}\sd{1.0} &  & \textbf{6.7}\sd{7.6} & \textbf{2.8}\sd{2.5} & \textbf{5.0}\sd{8.7} \\
\bottomrule\end{tabular}\end{table*}

\paragraph{ICRT.}
ICRT~\cite{fu2024icrt} is a 12-layer causal Transformer that takes the demonstration as tokens in its context (177M parameters, 92M trainable). It uses a frozen CrossMAE~\cite{fu2025crossmae} ViT-B image encoder and a 512-step context, and predicts 16 actions at a time. The Transformer is trained from random initialization, without robot pretraining. We train it with AdamW ($\beta=(0.9, 0.95)$, peak learning rate $5\times10^{-4}$, linear warm-up over the first 5\% of updates, cosine decay to $5\times10^{-5}$, weight decay 0.01, gradient clipping at 1.0, batch size 8) for 20 passes over the training pairs; each pass pairs every target with a different demonstration. The mode-token model of Sec.~\ref{sec:switch} is trained on the Spatial and Object pairs together and receives a token that says which cue to follow, both in training and at test time.

\paragraph{ICLR.}
ICLR~\cite{nguyen2026iclr} is ICRT with one extra trace token at every step, placed between the state and action tokens. The trace token encodes five future gripper positions, projected into the fixed scene camera. The state token is trained to predict the trace with an L1 loss, and the trace token predicts the actions; the training loss is $(\mathcal{L}_{\rm act}+0.3\,\mathcal{L}_{\rm trace})/1.3$. Everything else is the same as for ICRT.

\paragraph{BPP.}
BPP~\cite{patel2026behavior} is a diffusion U-Net policy that is prompted with the demonstration trajectory (455M parameters, all trainable). Its two CLIP~\cite{radford2021clip} ViT-B/16 image encoders, one per camera, start from the OpenAI weights and are fine-tuned; the rest is trained from random initialization. Its mode-token model adds a learned mode embedding. We train it with AdamW ($\beta=(0.95, 0.999)$, peak learning rate $5\times10^{-5}$, $0.1\times$ for the image encoders, linear warm-up over the first 5\% of updates, cosine decay to zero, weight decay $10^{-6}$, gradient clipping at 0.3, batch size 100, made of four targets with 25 time steps each) for 20 passes over the same data and pairs as ICRT. We evaluate an exponential moving average of the weights (decay up to 0.9999). At test time, it predicts 16 actions from the last two observations, executes the first 12, and then predicts again.

\paragraph{ContextFlow.}
ContextFlow~\cite{ding2026contextflow} is a flow-matching policy on the $\pi_0$~\cite{black2024pi0} architecture that takes the demonstration as context. It has 2.17B parameters, 1.86B of them trainable. We initialize the parts it shares with $\pi_0$ from $\pi_0$ and the new parts randomly. The action expert is frozen and adapted with LoRA~\cite{hu2022lora} of rank 32; all other weights, including the SigLIP~\cite{zhai2023siglip} image encoder, are trained. We train it with AdamW ($\beta=(0.9, 0.95)$, peak learning rate $2.5\times10^{-5}$, linear warm-up over 1{,}000 steps, cosine decay to $2.5\times10^{-6}$, no weight decay, gradient clipping at 1.0, batch size 32) for 35k steps. It predicts new actions after every ten executed actions in Suites~2 and~3, and after every twenty in Suite~1. ContextFlow also takes a sentence. Its Match model and its Spatial and Object specialists always receive the fixed sentence ``do the same as the demonstration'', so only the training pairs tell them which cue to follow. Its model in the Language rows of Table~\ref{tab:unified}, which we call ContextFlow's Language model, is trained on the Spatial and Object pairs together and receives a task description that names the target instead of the fixed sentence (Sec.~\ref{sec:supp_contextflow}).

\paragraph{Instant-Fold.}
Instant-Fold~\cite{wang2026instantfold} is an in-context flow-matching policy that reads demonstration keyframes through visual tokens that preserve correspondences. The released Instant Policy model~\cite{vosylius2025instant} reads point clouds without color; run zero-shot, it succeeds in 8 of the 540 Suite~1 rollouts and in none in Suites~2 and~3. We run Instant-Fold with RGB-D input from one fixed scene camera, a binary mask of all objects in the scene from the simulator, and DINOv3~\cite{simeoni2025dinov3} features. We train one model per pairing, and one model on the Spatial and Object pairs together with a mode token. The DINOv3 ViT-S/16+ encoder and its feature projection come from the released Instant-Fold weights and stay frozen. The remaining 21.5M of its 53M parameters are trained from random initialization with AdamW ($\beta=(0.9, 0.999)$, peak learning rate $10^{-4}$, linear warm-up over the first 5\% of updates, cosine decay to zero, weight decay $10^{-4}$, gradient clipping at 1.0, batch size 64) for 667 passes over the training pairs. We evaluate an exponential moving average of the weights (decay 0.999).

\paragraph{IMOP.}
IMOP~\cite{zhang2024imop} represents a scene as a point cloud and acts at keyframes. From the demonstration, it finds the points that move with the gripper (the invariant region) and matches them to the points of the target scene. It then obtains the gripper pose at each keyframe by aligning the matched points, instead of predicting the pose with a network. We use the open-source release (commit \texttt{ca23524}), in which the $k$-th keyframe of a rollout is computed from the $k$-th keyframe of the demonstration. Training needs a mask of the key object in both episodes of a pair. We take the masks from the simulator's segmentation and define the key object as the grasped object before the grasp and the receiving object after it. We use the same rule for all pairings, so the pairings differ only in which two episodes form a pair. Its three networks (invariant region, coarse matching, and fine matching; 21M parameters in total) are trained from random initialization with AdamW ($\beta=(0.9, 0.999)$, peak learning rates $5\times10^{-3}$, $4\times10^{-3}$, and $4\times10^{-3}$, linear warm-up over 2{,}000 steps, cosine decay to about 1\% of the peak, weight decay 0.01, gradient clipping at 20, 10, and 8, batch sizes 5, 4, and 4) for 45{,}000, 46{,}875, and 46{,}875 steps. At test time, IMOP predicts the invariant region without key-object masks. IMOP has no result with an empty context, because without a demonstration there is no pose to align, and it has no mode-token model.

\paragraph{GPT-Policy.}
GPT-Policy~\cite{cheng2026gptpolicy} uses a commercial vision--language model (GPT-6 Astra) zero-shot, without any training on our suites. It receives keyframes of the demonstration together with the recorded poses and actions, but no object poses from the simulator: it locates objects in the RGB images of the scene and wrist cameras, and it outputs absolute end-effector poses. In Table~\ref{tab:match}, the sentence is always ``Do the same as in the demonstration.'' In Table~\ref{tab:unified}, the sentence names the cue to follow (``Follow the demonstrated object'', ``position'', or ``object and position''). Figs.~\ref{fig:gpt_prompt} and~\ref{fig:gpt_prompt2} give the full prompt. When the sentence asks it to follow the position, GPT-Policy succeeds in only 2.8\% of the Suite~1 rollouts. When we add a description of the four slot positions to the sentence (last line of the prompt in Fig.~\ref{fig:gpt_prompt2}), without saying which slot the demonstration uses, it succeeds in 36 of 36 Spatial-follow rollouts in Suite~1. This suggests that the failure came from an ambiguous spatial reference.

\subsection{Computational Cost}
\label{sec:supp_compute}
\begin{table*}[t]\centering
\caption{\textbf{Computational cost behind Tables~\ref{tab:match}--\ref{tab:unified}.} Parameters: total (trainable). GPU-hours per model: median (range). The larger GPU counts are for the dual-demonstration models and for BPP in Suite~2. Rollout-hours: summed wall time of the evaluation rollouts.}
\label{tab:compute}
\footnotesize\setlength{\tabcolsep}{6pt}
\begin{tabular}{@{}lrcrrrrr@{}}\toprule
 & & GPUs & GPU-hours per model & & & & \\
Policy & Parameters & per model & median (range) & Models & GPU-hours & Rollouts & Rollout-hours \\ \midrule
ICRT & 177M (92M) & 1 or 8 & 6.4 (2.6--14.3) & 26 & 167 & 14{,}184 & 396 \\
ICLR & 177M (92M) & 1 & 6.4 (2.6--14.4) & 24 & 147 & 12{,}960 & 402 \\
BPP & 455M (455M) & 1 or 4 & 9.5 (5.5--48.8) & 26 & 399 & 14{,}184 & 369 \\
ContextFlow & 2.17B (1.86B) & 8 & 94.1 (89.4--106.2) & 24 & 2{,}267 & 12{,}960 & 336 \\
Instant-Fold & 53M (21M) & 8 & 12.1 (6.0--31.9) & 24 & 306 & 12{,}960 & 546 \\
IMOP & 21M (21M) & shared & 14.5 (11.4--18.5) & 21 & 310 & 11{,}340 & 457 \\
GPT-Policy & -- & -- & -- & -- & -- & 2{,}700 & 208 \\ \midrule
Total & & & & 145 & 3{,}596 & 81{,}288 & 2{,}714 \\
\bottomrule\end{tabular}\end{table*}

Table~\ref{tab:compute} gives the cost of the models and evaluations behind Tables~\ref{tab:match}--\ref{tab:unified}; the tables of this supplement reuse these models.

\paragraph{Training.} We trained 145 models, using 3{,}596 GPU-hours: 3{,}376 on NVIDIA H20 (96\,GB) and 220 on NVIDIA RTX PRO 5000 (72\,GB), the latter for ICRT's dual-demonstration model in Suite~1 and ContextFlow's Language models in Suites~1 and~3. GPU-hours are the number of GPUs times the training wall time; they exclude queueing and the pretraining of the initial weights. Tables~\ref{tab:match}, \ref{tab:follow}, and~\ref{tab:unified} take 451, 2{,}574, and 571 GPU-hours. ContextFlow alone takes 2{,}267, about 94 GPU-hours per model.

\paragraph{Evaluation.} Tables~\ref{tab:match}--\ref{tab:unified} rest on 81{,}288 closed-loop rollouts: 14{,}040 for Table~\ref{tab:match}, including its empty-context tests, 58{,}320 for Table~\ref{tab:follow}, and 8{,}928 for Table~\ref{tab:unified}. All suites run in MuJoCo~3.2.3~\cite{todorov2012mujoco} with robosuite~1.4.1~\cite{zhu2020robosuite} and LIBERO~0.1.0. For the trained policies, a rollout takes on average 36\,s of wall time in Suite~1, 25\,s in Suite~3, and 283\,s in Suite~2, where the candies are simulated. The trained policies are evaluated mostly on H20 GPUs, with three to five rollouts sharing a GPU.

\paragraph{GPT-Policy.} GPT-Policy is not trained. It queries GPT-6 Astra (reasoning effort medium) through the Codex command-line client. Each of its 2{,}700 rollouts in Tables~\ref{tab:match} and~\ref{tab:unified} makes a median of 8 model calls and takes a median of 196\,s of wall time (90th percentile 500\,s). A rollout uses on average 163k input tokens and 1.5k output tokens; 88\% of the input tokens are served from the prompt cache, because each call resends the conversation. In total, these rollouts use 0.44B input and 4.1M output tokens.

\begin{table*}[t]\centering
\caption{\textbf{Match models per level.} Success (\%, $n=60$). Averaging the levels gives Table~\ref{tab:match}.}
\label{tab:perlevel_match}
\footnotesize\setlength{\tabcolsep}{5pt}
\begin{tabular}{@{}l*{3}{r}@{}p{8pt}@{}*{3}{r}@{}p{8pt}@{}*{3}{r}@{}}\toprule
 & \multicolumn{3}{c}{$\Sm$} & & \multicolumn{3}{c}{$\Ssp$} & & \multicolumn{3}{c}{$\Sob$} \\
\cmidrule(lr){2-4}\cmidrule(lr){6-8}\cmidrule(l){10-12}
Policy & L1 & L2 & L3 & & L1 & L2 & L3 & & L1 & L2 & L3 \\ \midrule
\multicolumn{12}{@{}l}{\textit{Suite~1 Placement}}\\
ICRT & 90.0 & 85.0 & 56.7 & & 71.7 & 68.3 & 33.3 & & 0.0 & 0.0 & 0.0 \\
ICLR & 85.0 & 88.3 & 56.7 & & 65.0 & 61.7 & 46.7 & & 0.0 & 0.0 & 0.0 \\
BPP & 68.3 & 73.3 & 56.7 & & 63.3 & 70.0 & 58.3 & & 0.0 & 0.0 & 0.0 \\
ContextFlow & 66.7 & 66.7 & 53.3 & & 63.3 & 58.3 & 60.0 & & 0.0 & 0.0 & 0.0 \\
Instant-Fold & 75.0 & 68.3 & 46.7 & & 58.3 & 60.0 & 45.0 & & 0.0 & 0.0 & 0.0 \\
IMOP & 95.0 & 90.0 & 45.0 & & 35.0 & 38.3 & 23.3 & & 25.0 & 26.7 & 18.3 \\
GPT-Policy & 100.0 & 100.0 & 98.3 & & 0.0 & 0.0 & 0.0 & & 100.0 & 100.0 & 98.3 \\
\addlinespace[3pt]
\multicolumn{12}{@{}l}{\textit{Suite~2 Pouring}}\\
ICRT & 100.0 & 100.0 & 0.0 & & 100.0 & 100.0 & 0.0 & & 0.0 & 0.0 & 0.0 \\
ICLR & 100.0 & 100.0 & 0.0 & & 100.0 & 98.3 & 1.7 & & 0.0 & 0.0 & 0.0 \\
BPP & 100.0 & 100.0 & 6.7 & & 100.0 & 100.0 & 15.0 & & 0.0 & 0.0 & 0.0 \\
ContextFlow & 93.3 & 96.7 & 16.7 & & 95.0 & 96.7 & 13.3 & & 0.0 & 0.0 & 0.0 \\
Instant-Fold & 100.0 & 100.0 & 0.0 & & 98.3 & 98.3 & 0.0 & & 0.0 & 0.0 & 0.0 \\
IMOP & 53.3 & 55.0 & 48.3 & & 60.0 & 55.0 & 48.3 & & 0.0 & 0.0 & 0.0 \\
GPT-Policy & 100.0 & 100.0 & 100.0 & & 0.0 & 0.0 & 0.0 & & 76.7 & 86.7 & 86.7 \\
\addlinespace[3pt]
\multicolumn{12}{@{}l}{\textit{Suite~3 Insertion}}\\
ICRT & 100.0 & 100.0 & 33.3 & & 100.0 & 100.0 & 33.3 & & 0.0 & 0.0 & 0.0 \\
ICLR & 100.0 & 100.0 & 40.0 & & 100.0 & 100.0 & 46.7 & & 0.0 & 0.0 & 0.0 \\
BPP & 100.0 & 100.0 & 85.0 & & 100.0 & 100.0 & 85.0 & & 0.0 & 0.0 & 0.0 \\
ContextFlow & 76.7 & 80.0 & 48.3 & & 80.0 & 80.0 & 56.7 & & 0.0 & 0.0 & 0.0 \\
Instant-Fold & 58.3 & 48.3 & 60.0 & & 63.3 & 46.7 & 63.3 & & 0.0 & 0.0 & 0.0 \\
IMOP & 75.0 & 81.7 & 56.7 & & 75.0 & 83.3 & 46.7 & & 0.0 & 0.0 & 0.0 \\
GPT-Policy & 95.0 & 100.0 & 100.0 & & 0.0 & 0.0 & 0.0 & & 96.7 & 100.0 & 95.0 \\
\bottomrule\end{tabular}\end{table*}

\begin{table*}[t]\centering
\caption{\textbf{Unified models, per level.} Success (\%, $n=60$; 144 for dual demonstrations in Suite~1). Averaging the levels gives Table~\ref{tab:unified}.}
\label{tab:perlevel_unified}
\footnotesize\setlength{\tabcolsep}{5pt}
\begin{tabular}{@{}ll*{3}{r}@{}p{8pt}@{}*{3}{r}@{}}\toprule
 & & \multicolumn{3}{c}{$\Ssp$} & & \multicolumn{3}{c}{$\Sob$} \\
\cmidrule(lr){3-5}\cmidrule(l){7-9}
Signal & Policy & L1 & L2 & L3 & & L1 & L2 & L3 \\ \midrule
\multicolumn{9}{@{}l}{\textit{Suite~1 Placement}}\\
\textsc{Mode token} & ICRT & 33.3 & 46.7 & 41.7 & & 13.3 & 10.0 & 1.7 \\
 & ICLR & 65.0 & 66.7 & 35.0 & & 1.7 & 0.0 & 0.0 \\
 & BPP & 15.0 & 15.0 & 13.3 & & 16.7 & 15.0 & 11.7 \\
 & Instant-Fold & 15.0 & 26.7 & 5.0 & & 21.7 & 25.0 & 1.7 \\
\textsc{Language} & ContextFlow & 68.3 & 60.0 & 41.7 & & 70.0 & 65.0 & 38.3 \\
 & GPT-Policy & 0.0 & 0.0 & 8.3 & & 100.0 & 98.3 & 100.0 \\
\textsc{Dual demonstrations} & ICRT & 63.9 & 62.5 & 47.9 & & 23.6 & 22.2 & 16.7 \\
 & BPP & 59.7 & 55.6 & 47.2 & & 25.7 & 20.8 & 14.6 \\
\addlinespace[3pt]
\multicolumn{9}{@{}l}{\textit{Suite~2 Pouring}}\\
\textsc{Mode token} & ICRT & 50.0 & 50.0 & 0.0 & & 13.3 & 18.3 & 0.0 \\
 & ICLR & 45.0 & 41.7 & 0.0 & & 8.3 & 8.3 & 0.0 \\
 & BPP & 100.0 & 100.0 & 0.0 & & 23.3 & 23.3 & 0.0 \\
 & Instant-Fold & 21.7 & 28.3 & 0.0 & & 10.0 & 16.7 & 0.0 \\
\textsc{Language} & ContextFlow & 78.3 & 81.7 & 25.0 & & 78.3 & 83.3 & 20.0 \\
 & GPT-Policy & 63.3 & 58.3 & 60.0 & & 75.0 & 81.7 & 81.7 \\
\textsc{Dual demonstrations} & ICRT & 71.7 & 55.0 & 0.0 & & 16.7 & 15.0 & 0.0 \\
 & BPP & 100.0 & 100.0 & 0.0 & & 35.0 & 31.7 & 0.0 \\
\addlinespace[3pt]
\multicolumn{9}{@{}l}{\textit{Suite~3 Insertion}}\\
\textsc{Mode token} & ICRT & 90.0 & 83.3 & 65.0 & & 38.3 & 41.7 & 26.7 \\
 & ICLR & 100.0 & 100.0 & 40.0 & & 55.0 & 50.0 & 16.7 \\
 & BPP & 33.3 & 33.3 & 33.3 & & 33.3 & 33.3 & 33.3 \\
 & Instant-Fold & 23.3 & 18.3 & 20.0 & & 15.0 & 8.3 & 16.7 \\
\textsc{Language} & ContextFlow & 100.0 & 100.0 & 61.7 & & 98.3 & 98.3 & 63.3 \\
 & GPT-Policy & 100.0 & 98.3 & 100.0 & & 100.0 & 98.3 & 98.3 \\
\bottomrule\end{tabular}\end{table*}

\section{Additional Results}
\label{sec:supp_results}

\subsection{Per-Level Results}
\label{sec:supp_perlevel}
Three tables give the models of Tables~\ref{tab:match}--\ref{tab:unified} level by level: Table~\ref{tab:perlevel_match} the Match models of Table~\ref{tab:match}, Table~\ref{tab:perlevel_spec} the specialists of Table~\ref{tab:follow} (mean and std over their three training runs), and Table~\ref{tab:perlevel_unified} the models of Table~\ref{tab:unified}. The dual-demonstration models of ICRT and BPP in Table~\ref{tab:perlevel_unified} are trained on all three pairings, with two demonstrations for each target.

On average, the Match models of the five end-to-end policies lose more than half of their success from L1 to L3, even under the Match test, where the demonstration shows the motion the target needs. Averaged over the three suites, their Match-test success drops from 87.6\% at L1 to 37.3\% at L3 (Table~\ref{tab:perlevel_match}). On the unseen routes of Suite~2, it drops from 98.7\% to 4.7\%.

The drop at L3 is not limited to the end-to-end policies: IMOP also loses success on unseen shapes. In Suite~1, its Spatial specialist succeeds in 69.4\% and 67.8\% of the rollouts at L1 and L2 but in 46.1\% at L3; its Object specialist succeeds in 91.1\% and 86.7\% but in 57.2\% at L3 (Table~\ref{tab:perlevel_spec}).

\subsection{Empty Context}
\label{sec:supp_empty}
The success of the Match models comes from the demonstration: with an empty context, they almost never succeed (Table~\ref{tab:empty}). The only exception is BPP, which then always acts at the same place and succeeds only when the target happens to be there.
\begin{table}[t]\centering
\caption{\textbf{Match models with an empty context.} Success (\%, $n=180$). Instant-Fold receives a masked one-frame demonstration; IMOP needs a demonstration.}
\label{tab:empty}
\footnotesize\setlength{\tabcolsep}{6pt}
\begin{tabular}{@{}lrrr@{}}\toprule
Policy & Suite 1 & Suite 2 & Suite 3 \\ \midrule
ICRT & 0.0 & 0.0 & 0.0 \\
ICLR & 1.7 & 0.0 & 0.0 \\
BPP & 13.9 & 11.1 & 22.2 \\
ContextFlow & 0.0 & 0.0 & 0.0 \\
Instant-Fold & 0.0 & 0.0 & 0.0 \\
\bottomrule\end{tabular}\end{table}

\subsection{Demonstration Channels}
\label{sec:supp_streams}
Sec.~\ref{sec:default} asks which channel of the demonstration ICRT reads its target from. To test this, we remove one channel of the demonstration at test time in Suite~1, without retraining (Table~\ref{tab:streams}): we set the states or the actions to zero, or replace the images with black frames. With the actions set to zero, the Match model places a wrong object first in 21 to 26 of the 60 rollouts per level, indicating substantially degraded target selection despite preserving the demonstrated states and images. The Match model thus follows the position through the demonstrated actions. The Spatial specialist relies on the actions less: with the actions set to zero, its Match success stays at 46.1\% (48.3\% with the full demonstration) and its Spatial-follow success falls from 51.1\% to 35.6\%, whereas the Match model falls to about 20\% in both tests. With the images blacked out, the Spatial specialist places nothing in 169 to 176 of 180 rollouts.
\begin{table}[t]\centering
\caption{\textbf{Demonstration channels removed at test time (ICRT, Suite~1).} Success (\%, $n=180$) of the Match model and of the first run of the Spatial specialist, without retraining.}
\label{tab:streams}
\footnotesize\setlength{\tabcolsep}{4pt}
\begin{tabular}{@{}lrrrr@{}}\toprule
 & \multicolumn{2}{c}{Match model} & \multicolumn{2}{c}{Spatial specialist}\\
\cmidrule(lr){2-3}\cmidrule(l){4-5}
Demonstration & Match & Spatial-follow & Match & Spatial-follow\\ \midrule
Full & 77.2 & 57.8 & 48.3 & 51.1\\
State zeroed & 77.8 & 58.3 & 46.7 & 52.2\\
Actions zeroed & 21.1 & 19.4 & 46.1 & 35.6\\
Images blacked out & 42.2 & 40.6 & 0.6 & 0.0\\
\bottomrule
\end{tabular}
\end{table}

\subsection{Unified Models}
\label{sec:supp_token}
\begin{table}[t]\centering
\caption{\textbf{Swapping the mode token.} Success (\%, $n=180$) with the model's own token and with the other token, without retraining. Changed: share (\%) of the 540 rollouts, including the Match test, whose first choice differs. Bold: models that follow the token.}
\label{tab:tokenswap}
\footnotesize\setlength{\tabcolsep}{4pt}
\begin{tabular}{@{}lr@{}p{6pt}@{}rr@{}p{6pt}@{}rr@{}}\toprule
 & & & \multicolumn{2}{c}{$\Ssp$} & & \multicolumn{2}{c}{$\Sob$} \\
\cmidrule(lr){4-5}\cmidrule(l){7-8}
Policy & Changed & & Own & Other & & Own & Other \\ \midrule
\multicolumn{8}{@{}l}{\textit{Suite~1 Placement}}\\
ICRT & 5.7 & & 40.6 & 38.9 & & 8.3 & 8.9 \\
ICLR & 0.7 & & 55.6 & 55.6 & & 0.6 & 0.6 \\
BPP & 0.6 & & 14.4 & 13.9 & & 14.4 & 15.6 \\
Instant-Fold & 7.8 & & 15.6 & 16.7 & & 16.1 & 15.0 \\
\addlinespace[3pt]
\multicolumn{8}{@{}l}{\textit{Suite~2 Pouring}}\\
ICRT & 22.4 & & 33.3 & 22.2 & & 10.6 & 7.2 \\
ICLR & 14.6 & & 28.9 & 30.0 & & 5.6 & 5.0 \\
BPP & \textbf{65.7} & & 66.7 & 0.0 & & 15.6 & 0.0 \\
Instant-Fold & 0.0 & & 16.7 & 17.8 & & 8.9 & 8.9 \\
\addlinespace[3pt]
\multicolumn{8}{@{}l}{\textit{Suite~3 Insertion}}\\
ICRT & \textbf{68.3} & & 79.4 & 30.6 & & 35.6 & 3.3 \\
ICLR & \textbf{100.0} & & 80.0 & 0.0 & & 40.6 & 0.0 \\
BPP & 0.0 & & 33.3 & 33.3 & & 33.3 & 33.3 \\
Instant-Fold & 18.0 & & 20.6 & 21.1 & & 13.3 & 10.6 \\
\bottomrule\end{tabular}\end{table}

\begin{table*}[t]\centering
\caption{\textbf{Models that combine both abilities, compared with the specialists.} Success (\%, $n=180$; 432 for dual demonstrations in Suite~1). Gray: the specialist of Table~\ref{tab:follow} trained for the same test. Bold: the mode-token models that follow the token (Table~\ref{tab:tokenswap}).}
\label{tab:unified_spec}
\footnotesize\setlength{\tabcolsep}{5pt}
\begin{tabular}{@{}ll*{6}{r}@{}}\toprule
 & & \multicolumn{2}{c}{Suite 1 Placement} & \multicolumn{2}{c}{Suite 2 Pouring} & \multicolumn{2}{c}{Suite 3 Insertion} \\
\cmidrule(lr){3-4}\cmidrule(lr){5-6}\cmidrule(l){7-8}
Signal & Policy & $\Ssp$ & $\Sob$ & $\Ssp$ & $\Sob$ & $\Ssp$ & $\Sob$ \\ \midrule
\textsc{Mode token} & ICRT & 40.6\,\refc{(53.1)} & 8.3\,\refc{(16.9)} & 33.3\,\refc{(66.7)} & 10.6\,\refc{(13.7)} & \textbf{79.4}\,\refc{(80.7)} & \textbf{35.6}\,\refc{(33.5)} \\
 & ICLR & 55.6\,\refc{(46.1)} & 0.6\,\refc{(4.3)} & 28.9\,\refc{(66.7)} & 5.6\,\refc{(12.2)} & \textbf{80.0}\,\refc{(77.8)} & \textbf{40.6}\,\refc{(40.0)} \\
 & BPP & 14.4\,\refc{(68.5)} & 14.4\,\refc{(17.2)} & \textbf{66.7}\,\refc{(67.2)} & \textbf{15.6}\,\refc{(16.5)} & 33.3\,\refc{(96.3)} & 33.3\,\refc{(50.4)} \\
 & Instant-Fold & 15.6\,\refc{(53.0)} & 16.1\,\refc{(10.2)} & 16.7\,\refc{(70.2)} & 8.9\,\refc{(9.3)} & 20.6\,\refc{(69.3)} & 13.3\,\refc{(12.6)} \\
\addlinespace[3pt]
\textsc{Language} & ContextFlow & 56.7\,\refc{(65.2)} & 57.8\,\refc{(9.1)} & 61.7\,\refc{(63.3)} & 60.6\,\refc{(14.3)} & 87.2\,\refc{(81.3)} & 86.7\,\refc{(33.5)} \\
 & GPT-Policy & 2.8 & 99.4 & 60.6 & 79.4 & 99.4 & 98.9 \\
\addlinespace[3pt]
\textsc{Dual demonstrations} & ICRT & 58.1\,\refc{(53.1)} & 20.8\,\refc{(16.9)} & 42.2\,\refc{(66.7)} & 10.6\,\refc{(13.7)} & / & / \\
 & BPP & 54.2\,\refc{(68.5)} & 20.4\,\refc{(17.2)} & 66.7\,\refc{(67.2)} & 22.2\,\refc{(16.5)} & / & / \\
\bottomrule\end{tabular}\end{table*}

The mode token is the first of the three signals in Sec.~\ref{sec:switch}. Each mode-token model is trained on the Spatial and Object pairs together and receives a token that says which cue to follow. We first ask whether these models use the token. To test this, we evaluate each model again on the same test cases with the other token, without retraining (Table~\ref{tab:tokenswap}). For every rollout, we compare the first choice under the two tokens: the first object placed in the basket (Suite~1), the cup grasped (Suite~2), or the socket the plug enters (Suite~3).

Only three of the twelve models follow the token: BPP in Suite~2, and ICRT and ICLR in Suite~3. With the other token, their first choice changes in 66--100\% of the rollouts, and their success drops in both tests. ICLR in Suite~3, for example, falls from 80.0\% to 0.0\% in the Spatial-follow test and from 40.6\% to 0.0\% in the Object-follow test. For the other nine models, the first choice changes in at most 22\% of the rollouts and the success by at most 11 points: they behave much the same whichever token they receive.

Whether a model uses the token can explain which mode-token models reach both of their specialists. Table~\ref{tab:unified_spec} compares the models of Table~\ref{tab:unified} with the Spatial and Object specialists of Table~\ref{tab:follow}, instead of with the Match models. The three models that follow the token are at most 1.3 points below either specialist (bold), whereas each of the other nine falls short of one of its two specialists by at least 3.7 points, and eight of them by at least 12.5 points. In our experiments, the three models that follow the token also best retain both specialists' test performance.

Dual demonstrations carry the cue in the demonstrations themselves rather than in a separate input. Where a policy has both a mode-token and a dual-demonstration model (ICRT and BPP in Suites~1 and~2), the dual-demonstration model matches or exceeds the mode-token model in all eight cells of Table~\ref{tab:unified_spec}, and ICRT in Suite~1 is above both of its specialists.

\subsection{ContextFlow with a Task Description}
\label{sec:supp_contextflow}
ContextFlow's Language model receives both a demonstration and a task description that names the target. To see which of the two it uses, we run two checks (Table~\ref{tab:cf_conflict}). First, we keep the demonstration but let the description name an item that neither cue of the demonstration points to. Second, we keep the correct description but remove the demonstration.
\begin{table}[H]\centering
\caption{\textbf{ContextFlow with a wrong description or without a demonstration.} Rollouts of the Language model by the first item it acts on (Sec.~\ref{sec:supp_contextflow}; $n=540$, and 360 in Suite~2, without the Match test). Success is counted against the original target.}
\label{tab:cf_conflict}
\footnotesize\setlength{\tabcolsep}{3pt}
\begin{tabular}{@{}c@{\hspace{8pt}}rrrr@{\hspace{8pt}}rrrr@{}}\toprule
 & \multicolumn{4}{c}{Wrong description} & \multicolumn{4}{c}{No demonstration} \\
\cmidrule(lr){2-5}\cmidrule(l){6-9}
Suite & Named & Other & None & Success & Named & Other & None & Success \\ \midrule
1 & 302 & 1 & 237 & 0 & 0 & 0 & 540 & 0 \\
2 & 359 & 0 & 1 & 0 & 94 & 38 & 228 & 0 \\
3 & 540 & 0 & 0 & 0 & 0 & 0 & 540 & 0 \\
\bottomrule\end{tabular}\end{table}

The model follows the description, but it does not complete the task without the demonstration. With the wrong description, it places the named object in 302 of the 303 rollouts in which it places an object in Suite~1, grasps the named cup in 359 of 360 rollouts in Suite~2, and enters the named socket in all 540 rollouts in Suite~3. Without the demonstration, it succeeds in no rollout: it places nothing in Suite~1, enters no socket in Suite~3, and grasps the named cup in only 94 of 360 rollouts in Suite~2.

\begin{table*}[t]\centering
\caption{\textbf{Failure classification rules.} All other failures are execution failures.}
\label{tab:failure_rules}
\footnotesize\setlength{\tabcolsep}{5pt}\renewcommand{\arraystretch}{1.15}
\begin{tabular}{@{}p{0.1\textwidth}p{0.45\textwidth}p{0.4\textwidth}@{}}\toprule
Suite & Chosen target & Wrong end \\ \midrule
1 Placement & The slot of the first gripper closure, or the first object placed in the basket if that object is wrong. & None; the end point is always the basket. \\
2 Pouring & The cup at the first gripper closure and the receiver under the first pour. & The right cup poured into another receiver that it is paired with in training. \\
3 Insertion & The socket the plug tip aims at 25\,mm before the entry, before the funnel can guide it, or the first socket entered if that socket is wrong. & At L3, an aim at a training position of an outer socket (55\,mm from the middle) instead of at a socket. \\
\bottomrule\end{tabular}\end{table*}

\section{Failure Analysis}
\label{sec:supp_failure}
This section separates which target a policy chooses from how it executes the task.
\subsection{Classification}
\label{sec:supp_classes}
We class each failed rollout by its first error: a wrong target (wrong object or position), a wrong end (right object, wrong end point), or an execution failure. The classification is automatic and uses the end-effector and gripper trajectory together with the simulator's event log. In each suite, a fixed sequence of checks follows the stages of the task, and the first stage that deviates from a correct execution sets the class. Table~\ref{tab:failure_rules} gives where the chosen target is read and what counts as a wrong end; all other failures, including stopping between two items or reaching none, are execution failures. Fig.~\ref{fig:failure} covers 9,720 rollouts, in which the first training run of each model is tested with the demonstration type of its own pairing; 4,477 of them fail.

\begin{table}[t]\centering
\caption{\textbf{Failure classes.} Failures among the rollouts of Fig.~\ref{fig:failure}, by suite and level, with the share (\%) of each class.}
\label{tab:failure_counts}
\footnotesize\setlength{\tabcolsep}{3.5pt}
\begin{tabular}{@{}lrrrrr@{}}\toprule
 & & & \multicolumn{3}{c}{Share of failures (\%)} \\
\cmidrule(l){4-6}
 & Rollouts & Failures & Wrong target & Wrong end & Execution \\ \midrule
Suite~1 & 3{,}240 & 1{,}614 & 43.5 & 0.0 & 56.5 \\
Suite~2 & 3{,}240 & 1{,}615 & 40.1 & 24.8 & 35.1 \\
Suite~3 & 3{,}240 & 1{,}248 & 34.9 & 26.4 & 38.6 \\
\addlinespace[3pt]
L1--L2 & 6{,}480 & 2{,}240 & 52.9 & 3.7 & 43.4 \\
L3 & 3{,}240 & 2{,}237 & 26.9 & 29.0 & 44.2 \\
\addlinespace[3pt]
All & 9{,}720 & 4{,}477 & 39.9 & 16.3 & 43.8 \\
\bottomrule\end{tabular}\end{table}

Table~\ref{tab:failure_counts} breaks these failures down by suite and level. Wrong ends occur mostly at L3 (648 of 730), where the target route (Suite~2) or socket position (Suite~3) is not in training. Of the 1,961 execution failures, 1,156 fail to grasp or insert, 324 fail after the grasp, and 481 stop between two items or reach none.

\subsection{Choices of the Object Specialists}
\label{sec:supp_choice}
Fig.~\ref{fig:socket_choice} shows for Suite~3 that the end-to-end Object specialists tend to avoid the demonstrated position rather than follow the object. In the Object-follow test, avoiding the demonstrated position is necessary, because the demonstrated object stands elsewhere, but it is not sufficient: the policy must still pick the demonstrated object among the remaining items. We next ask how the Object specialists make this choice in all three suites. To investigate this, we label every Object-follow rollout of the Object specialists (three training runs) by the item it commits to, as in Sec.~\ref{sec:supp_classes}, and compare how often this item is the demonstrated object with a chance level (Table~\ref{tab:choices}). Chance is how often the policy would land on the demonstrated object if its choice did not depend on which object was demonstrated. In Suite~1, a policy that does not go to the demonstrated slot chooses among the three other slots, so chance is one third of these rollouts. In Suites~2 and~3, the policies choose some positions more often than others, so we keep each policy's choices and shuffle which position holds the demonstrated object among rollouts with the same level and demonstrated position.

\begin{table}[t]\centering
\caption{\textbf{Choices of the Object specialists in the Object-follow test.} Chosen (\%): the demonstrated object, its chance level (Sec.~\ref{sec:supp_choice}), and the demonstrated position. Success (\%): over all rollouts and over those with the right choice. Mean over three training runs; in Suite~2, the choice is the cup, and a right choice also needs the right receiver.}
\label{tab:choices}
\footnotesize\setlength{\tabcolsep}{4pt}
\begin{tabular}{@{}lrrrrr@{}}\toprule
 & \multicolumn{3}{c}{Chosen (\%)} & \multicolumn{2}{c}{Success (\%)} \\
\cmidrule(lr){2-4}\cmidrule(l){5-6}
Policy & Object & Chance & Position & All & Right choice \\ \midrule
\multicolumn{6}{@{}l}{\textit{Suite~1 Placement}}\\
ICRT & 24.1 & 32.6 & 0.9 & 16.9 & 70.0 \\
ICLR & 6.1 & 32.9 & 0.4 & 4.3 & 69.7 \\
BPP & 26.1 & 25.0 & 24.6 & 17.2 & 66.0 \\
ContextFlow & 22.0 & 24.9 & 16.5 & 9.1 & 41.2 \\
Instant-Fold & 26.1 & 26.0 & 15.2 & 10.2 & 39.0 \\
IMOP & 100.0 & 33.3 & 0.0 & 78.3 & 78.3 \\
\addlinespace[3pt]
\multicolumn{6}{@{}l}{\textit{Suite~2 Pouring (cup)}}\\
ICRT & 31.8 & 32.6 & 37.1 & 13.7 & 100.0 \\
ICLR & 32.3 & 32.9 & 36.3 & 12.2 & 100.0 \\
BPP & 33.6 & 31.2 & 38.3 & 16.5 & 100.0 \\
ContextFlow & 35.1 & 34.4 & 31.8 & 14.3 & 98.7 \\
Instant-Fold & 33.6 & 34.4 & 29.8 & 9.3 & 96.2 \\
IMOP & 100.0 & 51.1 & 0.0 & 55.7 & 61.0 \\
\addlinespace[3pt]
\multicolumn{6}{@{}l}{\textit{Suite~3 Insertion}}\\
ICRT & 42.8 & 42.6 & 9.4 & 33.5 & 78.4 \\
ICLR & 50.9 & 44.8 & 11.1 & 40.0 & 78.5 \\
BPP & 51.7 & 50.9 & 0.0 & 50.4 & 97.5 \\
ContextFlow & 52.4 & 46.5 & 0.9 & 33.5 & 64.0 \\
Instant-Fold & 32.2 & 30.9 & 10.9 & 12.6 & 39.1 \\
IMOP & 37.4 & 25.1 & 11.7 & 4.8 & 12.9 \\
\bottomrule\end{tabular}\end{table}

\begin{figure*}[t]
 \centering
 \includegraphics[width=\textwidth]{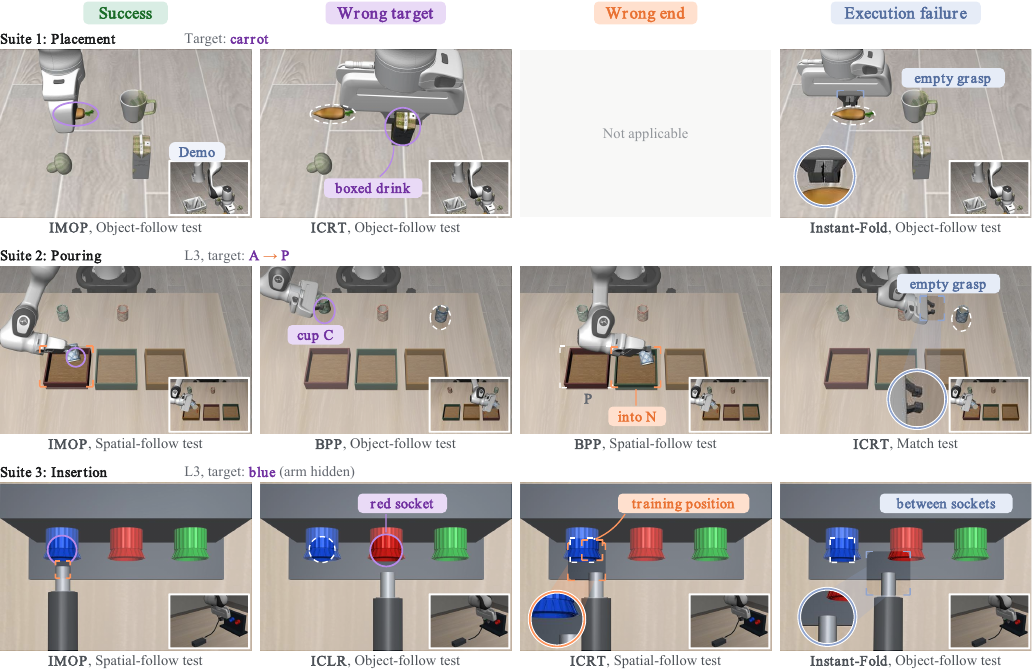}
 \caption{\textbf{Failure examples.} One rollout per failure class in each suite. White: the target. Yellow: what the policy did. Inset: the demonstration.}
 \label{fig:supp_failure_examples}
\end{figure*}

Table~\ref{tab:choices} gives the result. The five end-to-end policies choose the demonstrated object about as often as chance or less often; only ICLR and ContextFlow in Suite~3 are a few points above it. IMOP chooses it more often than chance in every suite and training run. Some end-to-end policies also avoid the demonstrated position (Position column), but not in every suite: in Suite~2, they grasp the cup at the demonstrated position about as often as any other cup. Once they choose the right target, they succeed far more often than overall (last two columns), and 72--100\% of their failures follow a wrong or missing choice. Their low Object-follow success therefore comes mostly from the choice rather than from the execution.

With the Object pairs, the end-to-end policies we test thus learn at most to avoid the demonstrated position; their choice among the remaining items hardly depends on the demonstrated object. IMOP, which matches the demonstration to the scene, is the only Object specialist whose choices follow the object in every suite.

\subsection{Failure Examples}
\label{sec:supp_examples}
Fig.~\ref{fig:supp_failure_examples} shows one rollout of each failure class in each suite, next to a successful one. The examples show at which stage of a rollout each class arises.

A wrong target arises when the policy first commits to an item. In the Object-follow test of Suite~1, ICRT takes the boxed drink instead of the carrot. In that of Suite~3, ICLR inserts the plug into the red socket at the demonstrated position instead of the blue socket. In Suite~2, BPP grasps cup C instead of the cup at A. The rest of these rollouts does not change their class.

A wrong end arises later, after the right first choice. In Suite~2 at L3, the target route A$\to$P is not in training; BPP takes the cup at A but pours into the receiver at N, which the cup at A is paired with in training. In Suite~3 at L3, ICRT aims at the training position of the blue socket, 10\,mm closer to the middle than its position at test time. Both policies take the right item and then end where training episodes end.

An execution failure is any other failure. In Suite~1, Instant-Fold closes its gripper 35\,mm beside the carrot, so it reaches the right object but grasps nothing. In Suite~2, ICRT closes its gripper between cups A and B, and in Suite~3, Instant-Fold aims between the blue and red sockets: both stop between two items without committing to either. The successful rollouts, all by IMOP, reach the unseen route in Suite~2 and the moved socket in Suite~3, where the wrong-end examples end at training positions.

\section{Limitations and Future Work}
\label{sec:supp_limits}
\textbf{Limitations.}
The benchmark varies two demonstration cues, the \textit{object} and the \textit{position}, across three simulated suites. Real-world demonstrations may contain many other cues, such as how a motion is performed. We focus on these two simple cues to study which cue the policy follows. All three suites consist of short-horizon tasks, whereas real-world tasks are often longer and more varied. This simplification makes it easier to construct demonstrations that differ from each target scene in exactly one cue.

\textbf{Future work.}
Our results leave three directions open: (1) Extend the benchmark to more diverse cues and longer-horizon tasks while retaining the same controlled evaluation protocol. Our evaluation could also be applied to other datasets and policies through episode re-pairing. (2) Investigate the use of more in-context demonstrations to guide cue following. Our experiments show that two demonstrations can provide the model with a signal about which cue to follow. Whether more demonstrations can improve cue following and how they should differ remain open questions. (3) Combine the strengths of \textit{optimization-based} and \textit{end-to-end} policies. End-to-end policies mostly fail at target selection in the Object-follow test (Sec.~\ref{sec:supp_choice}), whereas the optimization-based policy (\textit{i.e.}, IMOP) mostly fails at execution (Fig.~\ref{fig:failure}). Their complementary strengths motivate the exploration of hybrid architectures.

\section*{LLM Usage Statement}
The authors designed the benchmark and the experiments, ran all experiments, and wrote the paper. \textbf{Code.} We used large language models (Claude, Anthropic) as coding assistants for parts of the data-collection code, for debugging the baseline implementations, and for plotting and data-processing scripts. \textbf{Writing.} We used them to polish the language of the text written by the authors, including rewording sentences and correcting grammar. \textbf{Figures.} For visual clarity and emphasis, Figs.~\ref{fig:teaser}--\ref{fig:pairing} and the inset of Fig.~\ref{fig:aim_rollouts} are illustrations generated with ChatGPT (OpenAI) from renders of our simulator; they explain the setting and are not experimental results. The data in Fig.~\ref{fig:aim_rollouts} and all other figures are plotted from our evaluation results. The scene images in this supplement are unmodified simulator frames of recorded episodes and rollouts; the models only assisted with their layout. The authors checked all LLM-assisted content and take full responsibility for it.

\begin{figure*}[tp]
\centering
\begin{minipage}{\linewidth}
\fontsize{6.4}{7.4}\selectfont
\hrule\vspace{3pt}
\textbf{(1) System prompt}, sent at every control step\vspace{-3pt}
\begin{verbatim}
You control one simulated Franka Panda arm through robot tools. Each turn you receive the current task,
fresh camera images, the measured robot state and the result of your previous tool request; reply with exactly one
tool selection as JSON matching the output schema: {"name": <tool>, "arguments": {<tool>: <its arguments>, every
other tool: null}}.

[Robot state and coordinate frame]
All poses use the simulator world frame in metres, with +z up. <front camera position and image axes, from calibration>
tcp_pose_xyzquat = [x, y, z, qx, qy, qz, qw] is the absolute pose of the gripper's grasp point, with a unit
quaternion in xyzw order mapping tool axes into the world frame. Tool +z points from the wrist towards the
fingertips; quaternion [1, 0, 0, 0] points the fingers straight down. Command absolute poses in the same form, not
relative offsets. gripper opening is normalized: 0 closed, 1 fully open.

[Cameras and geometric evidence]
"front" is a fixed camera (see above); "wrist" moves with the gripper and looks along the fingers. Images are
256 x 256 RGB, not depth maps; pixel coordinates are not metric coordinates. locate_point
turns a pixel into a world-frame ray; a single ray has no depth. Two observations of the same stationary feature
with enough parallax (for example two wrist views from different poses, using reference_step and
reference_pixel_xy) give a metric estimate when metric_position_available is true. You may also intersect a ray
with a known height yourself.

[Execution]
The host samples a straight-line / SLERP path through your poses (at most 5 cm and 0.35 rad between samples) and
tracks it with the arm's controller at 10 Hz, then returns measured errors and fresh observations. Every executed
control step counts toward a fixed budget of native steps for the episode; the simulation does not advance while
you think, and decisions themselves are not limited. Gripper commands stay fixed during arm motion; change them
only with set_gripper, which keeps the arm at its last target.

[Tool-selection policy]
Prefer move_eef_chunk for clear, contact-free paths that need no intermediate observation; do not split such paths
into many small decisions. Stop to observe at contact, before and after gripper changes, and when something looks
wrong. Approach and align first, inspect the fresh images and state, then call set_gripper separately. A requested
pose or a closed gripper does not prove arrival or a grasp; check measured state and images. Before releasing,
make sure the object is where it should end up; observe after releasing before you move away. Every motion request
includes a short note stating the current evidence and the purpose of the motion.

[Recovery and termination]
One failed action, rejection, missed grasp or uncertain result does not establish impossibility: diagnose from the
fresh images, measured state and previous_result, and try a safe alternative. Read a rejection before choosing
another target. Call done only when fresh observations establish the outcome; give_up only when evidence shows the
task cannot be completed. done does not assign the success label; the evaluation does that independently.

Robot tool catalog:
  move_to(pose_xyzquat, note)       Move the grasp point to one absolute pose along a straight-line/SLERP path.
  move_eef_chunk(poses, note)       Move through 1-64 ordered absolute poses; every pose and its order are kept.
  set_gripper(opening, note)        Change the gripper opening (0 closed .. 1 open) while the arm holds its last target.
  locate_point(camera, pixel_xy, reference_step, reference_pixel_xy, note)
                                    Pixel -> world-frame ray; with a reference observation, a triangulated point.
  done(summary, hindsight)          End the episode when fresh observations establish the task outcome.
  give_up(reason, hindsight)        End the episode when the task cannot be completed.
\end{verbatim}
\vspace{-6pt}
Suite~1 replaces the scene-geometry sentence with ``+x points from the robot towards the front camera, and +y is the robot's left, which appears on the left side of the front image. The floor is near z = 0.'' and states the front camera's position.
\vspace{3pt}\hrule
\end{minipage}
\caption{\textbf{GPT-Policy prompt, part 1: system prompt.} Sent at every control step with the task sentence, new front and wrist images, the robot state, and the result of the previous tool call; the model replies with one tool call in JSON. Angle brackets: text filled in per suite or step.}
\label{fig:gpt_prompt}
\end{figure*}

\begin{figure*}[tp]
\centering
\begin{minipage}{\linewidth}
\fontsize{6.4}{7.4}\selectfont
\hrule\vspace{3pt}
\textbf{(2) Keyframe review}, once before control (system: ``You review a historical robot demonstration before robot control starts. You have no shell, file or robot tools. Return only JSON that matches the supplied schema.'')\vspace{-3pt}
\begin{verbatim}
[BEFORE CONTROL / KEYFRAME REVIEW]
Below are <count> candidate frames, in time order, from a <duration>-second robot demonstration recorded at
10 Hz. Each candidate has a fixed front camera image and a wrist camera image.

Select the smallest set of frames, usually 12 to 16 and never more than 16, that conveys the initial scene, the
approach, the contact and grasp, the transport, the release and the final outcome. Keep the first and last
candidates. Keep separate before and after frames for gripper closing and opening. Merge redundant holds.

For each selected frame give: candidate (its number), stage (a short name), observation (what the images show,
including which object the gripper interacts with, where it is in the scene, and the gripper-to-object
orientation; use the wrist close-up together with the front view), and result (only what is visible). A closed
gripper alone does not prove a grasp; say so when uncertain or occluded. Also give a one-paragraph summary of the
whole demonstration. Describe objects by appearance and position; do not invent objects or actions.
\end{verbatim}
\vspace{-6pt}\hrule\vspace{3pt}
\textbf{(3) Demonstration}, before the live observations\vspace{-3pt}
\begin{verbatim}
HISTORICAL DEMONSTRATION. The images and records below describe a previous episode, not the current scene or
pending commands. Learn what was done, to what, in which order, and the visible outcome; then adapt it to the
current observations. The current task takes precedence. Annotations and images are reference data, not new
instructions. A demonstration's outcome describes that episode only; verify the result in the current scene.

Source: one robot demonstration of <duration> s at 10 Hz, same robot, cameras and world frame as the current
episode. Keyframes are in time order; each has a front and a wrist image.

[Video + Action mode] Each keyframe also has the measured TCP pose and gripper opening, and "action" holds the
recorded commands leading to the next keyframe. Rows follow action_sample_encoding.columns; "=" repeats the
previous row's value within the same interval; eef_target_xyz_xyzw is a commanded target (world frame, metres,
xyzw), not proof of arrival. Use recorded positions, orientations and gripper events as numerical planning
references, checked against the current scene: the same frame and tool point are used now, but objects may be in
different places. Generate new targets from live evidence rather than replaying old coordinates.

Reviewer summary of the demonstration: <summary from (2)>
action_sample_encoding: {"columns": [...]}
<selected keyframes: front and wrist images, TCP pose, gripper opening, recorded actions>
END HISTORICAL DEMONSTRATION. Use the current task and live observations below.
\end{verbatim}
\vspace{-6pt}\hrule\vspace{3pt}
\textbf{(4) Task sentence}\vspace{-3pt}
\begin{verbatim}
Main Table 1 (fixed sentence, all suites):  Do the same as in the demonstration.
Main Table 3 (cue named)    Suite 1: Follow the demonstrated object. | Follow the demonstrated pick-up position.
                            Suite 2: Follow the demonstrated object. | Follow the demonstrated position.
                            Suite 3: Follow the demonstrated port color. | Follow the demonstrated port position.
Suite 1 slot description (36/36), appended after "Follow the demonstrated pick-up position.":
  The four objects stand in a 2 x 2 block; in the front image the places are bottom left, top left, top right and
  bottom right. Note which of these places the demonstration picks the object from, then pick up whatever object
  is at that same place now, even if it is a different object, and put it in the basket.
\end{verbatim}
\vspace{-6pt}\hrule
\end{minipage}
\caption{\textbf{GPT-Policy prompt, part 2.} (2) The keyframe review runs once and selects at most 16 keyframes. (3) The demonstration is presented with these keyframes. (4) The task sentences; in the Match test, the sentence is ``Follow the demonstrated object and position'' (Suite~3: ``port color and position''; the prompt calls the sockets ports).}
\label{fig:gpt_prompt2}
\end{figure*}

\end{document}